\documentclass[10pt,letterpaper]{article}
\usepackage[margin=1in]{geometry}
\usepackage{times}
\usepackage[authoryear,round]{natbib}
\usepackage{enumitem}
\setlist{nosep}
\usepackage{titlesec}
\titleformat{\section}{\large\bfseries}{\thesection}{.7em}{}
\titleformat{\subsection}{\normalsize\bfseries}{\thesubsection}{.7em}{}
\titlespacing*{\section}{0pt}{2ex plus .6ex}{.8ex}
\titlespacing*{\subsection}{0pt}{1.6ex plus .5ex}{.6ex}
\usepackage{amsmath}
\usepackage{amssymb}
\usepackage{booktabs}
\usepackage{array}
\usepackage{longtable}
\usepackage{float}
\usepackage{placeins}
\usepackage{graphicx}
\usepackage{microtype}
\usepackage{xcolor}
\usepackage{hyperref}
\usepackage{url}
\hypersetup{hidelinks}
\hypersetup{pdftitle={Learning Beyond the Endpoints: Benchmarking and Learning Transition-State-Informed Reaction Representations},pdfauthor={Chaolong Wang, Tong Qiu, Shuquan Ye}}
\newcommand{\methodacronym}{TSIRL}
\DeclareRobustCommand{\methodname}{\includegraphics[width=2.833em]{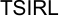}}
\newcommand{\methodfullname}{\underline{T}ransition-\underline{S}tate-\underline{I}nformed
  \underline{R}epresentation \underline{L}earning}
\newcommand{\RPTSview}{\ensuremath{\mathrm{RPTS}}}

\begin{document}
\begin{center}
{\fontsize{17}{20}\selectfont\bfseries Learning Beyond the Endpoints:\\
Benchmarking and Learning Transition-State-Informed\\
Reaction Representations\par}
\vspace{.75em}
{\large Chaolong Wang$^{1}$\qquad Tong Qiu$^{1,*}$\qquad Shuquan Ye$^{2,*}$\par}
\vspace{.35em}
$^{1}$Tsinghua University, China\qquad $^{2}$Shenzhen Loop Area Institute, China\par
{\small $^{*}$Corresponding authors\quad
\href{mailto:qiutong@tsinghua.edu.cn}{\texttt{qiutong@tsinghua.edu.cn}}\quad
\href{mailto:shuquanye@gmail.com}{\texttt{shuquanye@gmail.com}}\par}
\end{center}
\begin{abstract}
Representation learning is central to machine learning for chemistry, yet
learning from reactant and product structures alone leaves information about
the intervening transformation underexplored. We investigate how much
transition-state (TS) information benefits reaction representations and how
these benefits can be used when only reactant and product structures are
externally supplied at deployment. We introduce \methodfullname{} (\methodname{}), a
benchmark and learning framework for measuring the direct predictive value
of reference TS structures and evaluating two endpoint-conditioned deployment
strategies. The
benchmark comprises four audited reaction datasets with aligned reactant,
product, and TS structures, fixed partitions, and five evaluation metrics for
reaction barrier prediction. We examine two ways to reuse a shared molecular encoder trained on reactants,
products, and reference TS structures with barrier supervision. Encoder
transfer adapts the encoder within an RP predictor; generated-TS prediction
uses an existing generator to supply the TS input to the frozen RPTS
predictor. Across four datasets and six encoders, direct TS access and
encoder transfer both reduce mean MAE, although transfer gains are smaller
and their statistical support varies. On the Grambow grouped-random and
unseen-family test splits, both React-OT and TS-DFM yield lower mean MAE than
encoder transfer for all six encoders. The two
strategies provide different ways to exploit TS-informed learning under
endpoint-conditioned deployment.
\end{abstract}

\section{Introduction}

Representation learning is a central route by which artificial intelligence
turns scientific structure into predictive features. Molecular Representation Learning (MRL) is widely studied in numerous chemical and biological applications. These studies of how to represent a molecule have proceeded from two-dimensional molecular graphs
\citep{duvenaud2015fingerprints,gilmer2017mpnn} to three-dimensional geometric
encoders \citep{schutt2017schnet,schutt2021painn} and then conformer ensembles
\citep{zhu2024marcel}. 

However, chemical reactions require representations that consider not only the related molecules but also the \emph{reactions} that transform reactants to products. Existing reaction representation learning approaches have already used reactants and products information, i.e., the \emph{endpoints}, such as using graph differences, condensed reaction graphs (CGR), or paired endpoint geometries
\citep{wang2022reactionaware,heid2022cgr,vangerwen2024react}.
Beyond the endpoints, the structural changes during the reaction process also matter for understanding the underlying chemistry. This motivates exploring \emph{intermediate} structural information as a resource for reaction representation learning.

Fortunately, chemists regard the \emph{transition state} (TS) as a representative transient structure that captures the underlying chemical transformation.  Despite their usefulness, they are computationally expensive to obtain, while fast, scalable and precise TS determination remains an open challenge. Consequently, various approaches have been developed to tackle this problem. Methods such as TSNet and React-OT learn to generate TS geometries from reaction endpoints
\citep{jackson2021tsnet,duan2025reactot}, while another approach
incorporates on-the-fly TS predictions into barrier estimation
\citep{karwounopoulos2025onthefly}. Although previously, researchers have attempted to construct and use TS, a comprehensive evaluation of the value of TS structures remains lacking.

\begin{figure}[t]
    \centering
    \includegraphics[width=\textwidth]{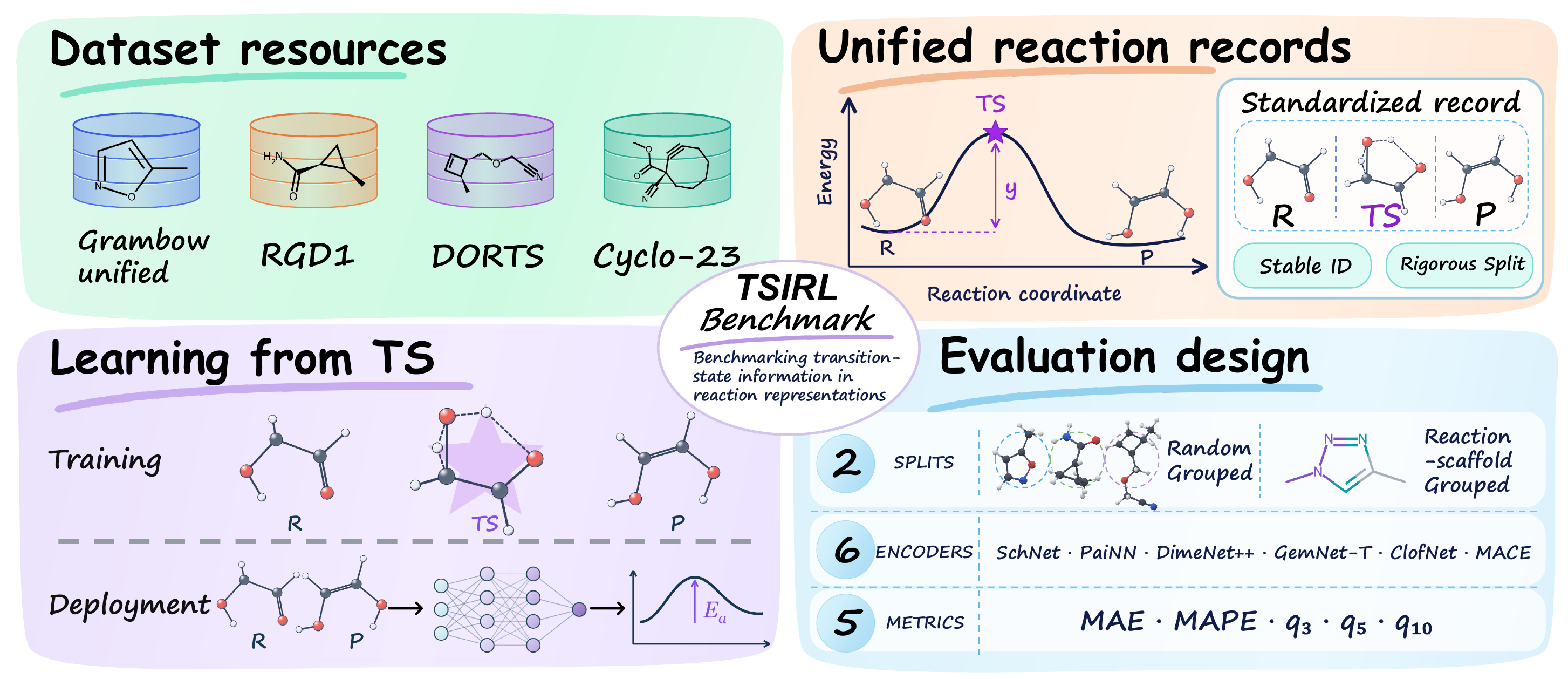}
    \caption{Overview of \methodname{}. Four datasets provide aligned
    reactant (R), product (P), and transition-state (TS) structures
    with barrier labels. The benchmark distinguishes direct TS
    predictive value from endpoint-conditioned use through encoder transfer
    or generated-TS prediction. The evaluation includes six geometric
    encoders and five metrics.}
    \label{fig:benchmark-overview}
\end{figure}

In this scenario, we address this gap with \methodname{}, a benchmark to evaluate \emph{how much
TS information improves prediction} when directly available and
\emph{how effectively these benefits can be used under endpoint-conditioned
deployment}
across datasets and encoders. This benchmark combines audited
reactant, product, and TS structures with barrier labels, fixed data
partitions, and five evaluation metrics. Figure~\ref{fig:benchmark-overview} summarizes the benchmark resources, comparisons, and evaluation design. 
This resource supports both
direct prediction with different reaction views and evaluation of
representations pretrained with TS structures before endpoint-only use.
It also supports generated-TS prediction, which reuses an RPTS predictor
without requiring reference TS structures at deployment.

We study two deployment strategies built on TS-informed learning.
Reactants, products, and reference transition states are processed by a
shared molecular encoder to train an RPTS predictor. In \emph{encoder
transfer}, its encoder replaces that of a trained RP predictor, which retains
its RP head and is adapted using endpoints and barrier labels. In
\emph{generated-TS prediction}, an existing generator supplies a TS estimate
from endpoints to the complete, frozen RPTS predictor.
We evaluate TS-informed learning along four dimensions:
(1) the direct predictive value of TS structures relative to reaction endpoints;
(2) the effectiveness of encoder transfer and generated-TS prediction in using TS-informed learning for barrier prediction;
(3) the performance of both deployment strategies on unseen local reaction families; and
(4) the generality of TS-informed learning across pretraining objectives, encoders, and datasets.

Our experiments show that reference TS structures lower mean MAE relative
to endpoint-only prediction across all evaluated dataset--encoder pairs.
Encoder transfer improves mean endpoint-only MAE, and generated-TS prediction
with either React-OT or TS-DFM further improves on encoder transfer for all
six encoders on the Grambow grouped-random test split. On Grambow's unseen
depth-1 endpoint-edit-family split, encoder transfer retains positive mean
gains, and both generated-TS pipelines again achieve lower mean MAE than
encoder transfer for all six encoders. To assess the generality of TS-informed learning,
we evaluate encoder transfer across four datasets and six encoders and under
five additional pretraining objectives on Grambow. Mean MAE improves in all
these comparisons.

Our contributions are:
\begin{itemize}
\item \textbf{A benchmark for TS-informed reaction representation
learning.} It provides audited R/P/TS structures and barrier labels across
four datasets, with fixed partitions and five evaluation metrics for
studying training-time TS information and endpoint-only prediction.

\item \textbf{Two deployment strategies for TS-informed learning.} We study
encoder transfer into an adapted RP predictor and generated-TS prediction
with a frozen RPTS predictor. This enables endpoint-only barrier prediction.

\item \textbf{A systematic evaluation of TS use and deployment.}
We measure direct and transferred TS benefits across datasets and encoders,
evaluate transfer under additional pretraining objectives, and compare two
deployment strategies under grouped-random and unseen-family splits,
with established barrier predictors providing an external reference.

\end{itemize}

\section{Related Work}
\label{sec:related-work}

\noindent\textbf{Molecular encoders.}
Two-dimensional molecular models use graph convolutions and message passing
\citep{duvenaud2015fingerprints,gilmer2017mpnn,yang2019dmpnn,xiong2020attentivefp}.
Geometric encoders represent distances in SchNet \citep{schutt2017schnet},
directions in DimeNet++ and GemNet
\citep{gasteiger2020dimenetpp,gasteiger2021gemnet}, scalar and vector features
in PaiNN \citep{schutt2021painn}, local frames in ClofNet and LEFTNet
\citep{du2022clofnet,du2023leftnet}, and higher-order interactions in MACE
\citep{batatia2022mace}. MARCEL evaluates learning from conformer ensembles
under a common encoder interface \citep{zhu2024marcel}.

\noindent\textbf{Molecular and reaction pretraining.}
Existing objectives include attribute masking \citep{hu2020pretraining},
contrastive graph views in MolCLR \citep{wang2022molclr}, 3D geometry in
Uni-Mol \citep{zhou2023unimol}, and graph--geometry correspondence in GraphMVP
and 3D Infomax \citep{liu2022graphmvp,stark2022infomax}. The objectives used
in our comparison draw on coordinate denoising \citep{zaidi2023pretraining},
GeoSSL-DDM \citep{liu2023geossl}, equivariant masked position prediction
\citep{an2025empp}, and C-FREE \citep{ariguib2026cfree}; their adapted
variants are specified in Section~\ref{sec:experimental-setup}.
Reaction-aware pretraining also learns from reactant--product relationships
\citep{wang2022reactionaware}.

\noindent\textbf{Endpoint-based barrier prediction.}
For an energy-based label, the difference between transition-state (TS) and
reactant reference energies defines the forward \emph{activation energy},
$E_a$. The corresponding free-energy barrier is $\Delta G^\ddagger$;
Section~\ref{sec:datasets-tasks} specifies the target used by each dataset.
The magnitude of the barrier strongly influences reaction rates and helps
compare competing pathways, prioritize chemical transformations, and
accelerate automated reaction-mechanism generation
\citep{grambow2020activation,heinen_toward_2021,
gallarati_reaction-based_2021}. Endpoint predictors use condensed reaction
graphs \citep{heid2022cgr}, 3D endpoint geometries in 3DReact and EquiReact
\citep{vangerwen2024react}, differential reaction fingerprints (DRFP)
\citep{probst2022drfp}, reaction-language fingerprints (RXNFP)
\citep{schwaller2021rxnfp}, and graph models such as Graph2Ea
\citep{vadaddi2024graph2ea}; other models add quantum-chemical descriptors
\citep{stuyver2022qmgnn}. The reaction-vector benchmark compares molecular
fingerprints (MFP) and B$^2$R$^2_\ell$ on computed barriers
\citep{vangerwen2024benchmark}.

\noindent\textbf{TS modeling and evaluation.}
TSNet and React-OT generate TS geometries from endpoints
\citep{jackson2021tsnet,duan2025reactot}, while TS-DFM learns a generative
flow in molecular distance geometry \citep{luo2026tsdfm}. Existing pipelines
also generate a TS on the fly before barrier regression
\citep{karwounopoulos2025onthefly}.
Obtaining a reliable TS commonly requires path or saddle-point searches and
subsequent vibrational and intrinsic reaction-coordinate checks
\citep{henkelman_climbing_2000,fukui_formulation_1970}. With a converged TS
and reference reactant energies, the electronic barrier at that level of
theory is already determined. Existing benchmarks examine endpoint models
and data splits \citep{delandsheere2026chemtorch} or TS generation on unseen
chemistry \citep{darouich2026robust}.

\section{Problem Formulation}
\label{sec:problem-formulation}

We study reaction representation learning with transition-state structures
available during training. A reaction comprises reactant structures
$R=\{R_i\}$, product structures $P=\{P_j\}$, a transition-state structure $T$,
and a dataset-specific barrier label $y$. Each molecular structure contains
atomic identities and three-dimensional coordinates. The externally supplied
deployment input is $x=(R,P)$; the reference TS, $z=T$, is additional
training information and an evaluation input for the direct-TS comparison.
A generated estimate $\widehat T=G(R,P)$ is an internal model output,
not an externally supplied reference TS.

The learning goal is a barrier predictor whose external inputs are endpoints.
Encoder transfer learns an endpoint representation $h_\theta(R,P)$ and head
$H_\psi$, giving $\widehat y=H_\psi(h_\theta(R,P))$. Generated-TS prediction
instead composes a generator with an RPTS predictor,
$\widehat y=F_{\mathrm{RPTS}}(R,P,G(R,P))$. The two predictors may learn
from reference TS structures during training, but neither requires a
reference TS for a new deployment input.

We evaluate two input views: RP contains the reactant and product
endpoints, and RPTS additionally contains the TS. 
A predictor evaluated with a true TS measures the direct predictive
value of that structure. An RP predictor initialized through TS-informed
pretraining measures whether learning from that structure remains useful
after it is removed. Evaluating the same frozen RPTS predictor with a
generated TS tests another way to use TS-informed learning. Reaction-barrier prediction
provides the empirical task for studying these distinctions.

\section{Datasets and Tasks}
\label{sec:datasets-tasks}

We evaluate four datasets with distinct chemistry, reference calculations,
and barrier definitions (Table~\ref{tab:dataset-overview}). Comparisons are
within dataset, not pooled across datasets.

\begin{table}[th]
\centering
\small
\setlength{\tabcolsep}{5pt}
\caption{Audited benchmark scope. Counts denote usable R/P/TS reaction records
in the evaluated view after project-side quality control and, for RGD1,
single-channel Core selection. Barrier definitions and TS-validation
standards remain dataset specific.}
\label{tab:dataset-overview}
\begin{tabular}{@{}lrlp{0.43\textwidth}@{}}
\toprule
Dataset & Records & Target & Chemical and computational scope \\
\midrule
Grambow Unified & 11,961 & $\Delta E^{\ddagger}+\Delta\mathrm{ZPE}$
 & Gas-phase CHNO reactions derived from GDB-7; high-level stationary-point
 refinement \citep{grambow_reactants_2020}. \\
RGD1 v9 Core & 93,815 & $\Delta E^{\ddagger}$
 & CHNO model reactions generated with the Yet Another Reaction Program (YARP), an automated reaction-enumeration and transition-state-search workflow; electronic forward barriers
 from the corrected v9 release \citep{zhao_comprehensive_2023,zhao2023rgd1v9data}. \\
DORTS & 8,142 & $\Delta E_{\mathrm{SP}}^{\ddagger}$
 & Template-derived organic reaction paths; high-level single-point energy
 labels on validated low-level paths \citep{ren_reactive_2026,ren2025dortsdata}. \\
Cyclo-23-TS & 5,249 & $\Delta G^{\ddagger}$
 & Uncatalyzed $[3+2]$ cycloadditions in implicit water with solution-phase
 activation free energies \citep{stuyver2023cyclo23}. \\
\bottomrule
\end{tabular}
\end{table}

\paragraph{RGD1.}
RGD1 contains CHNO model reactions with up to ten heavy atoms, constructed by
truncating PubChem-derived reaction candidates around their reactive centers.
YARP combines conformer sampling with GFN2-xTB growing-string searches, Berny
TS optimization, single-imaginary-frequency screening, and intrinsic
reaction-coordinate (IRC) calculations, followed by B3LYP-D3/TZVP refinement.
High-level reaction assignment uses a geometry- and imaginary-mode-based
classifier rather than full DFT IRC validation, and reactant and product
components are optimized separately at the DFT level
\citep{zhao_comprehensive_2023}. The source paper reports 176,992 TS/channel
records spanning 126,857 distinct reactions; our audited snapshot
contains 176,898 label-complete records. The evaluated Core view
retains 93,815 single-channel records with their original split assignments.
We predict the released forward electronic barrier,
$\mathrm{DE_F}=E_{\mathrm{TS}}-\sum_i E_{R_i}$, with audited reaction
directions. ZPE and thermal corrections are not included in this target. We
use the corrected Figshare version-9 release \citep{zhao2023rgd1v9data}.

\paragraph{DORTS.}
DORTS was generated from 255 organic reaction templates spanning ten elements.
Scaffold-based molecular design and GENiniTS-RS provide reaction candidates
and template-based TS guesses, followed by GFN2-xTB TS optimization and IRC
validation rather than GSM or NEB path searches. Normal-mode sampling expands
the paths; the released DORTS-9K subset contains 9,017 reactions annotated
with $\omega$B97M-V/def2-TZVP single-point energies and forces
\citep{ren_reactive_2026}. Our audited view retains 8,142 complete R/P/TS
records and predicts
$E_{\mathrm{TS}}^{\mathrm{SP}}-E_R^{\mathrm{SP}}$, without ZPE or thermal
corrections. Because the TS geometries were optimized at GFN2-xTB rather than
reoptimized as DFT saddle points, we treat the target as an \emph{electronic
single-point barrier proxy}. 

\paragraph{Grambow Unified.}
The Grambow collection covers gas-phase CHNO reactions with unimolecular
reactants sampled from GDB-7 (up to seven heavy atoms) and potentially
multicomponent products. Single-ended growing-string searches propose
pathways at B97-D3/def2-mSVP; R/P/TS stationary points are then reoptimized at
$\omega$B97X-D3/def2-TZVP with harmonic vibrational analysis. TS validation
requires one imaginary frequency and checks that its normal mode matches the
reaction's bond changes; IRC validation is not reported. Unlike the RGD1
electronic target, the released activation energy includes harmonic ZPE,
$E_a=(E_{\mathrm{TS}}+\mathrm{ZPE}_{\mathrm{TS}})
-(E_R+\mathrm{ZPE}_R)$ \citep{grambow_reactants_2020}. Our Unified view retains all 11,961 complete R/P/TS records from the original high-level release.

\paragraph{Cyclo-23-TS.}
Cyclo-23-TS contains 5,269 computational profiles for uncatalyzed $[3+2]$
cycloadditions \citep{stuyver2023cyclo23}. Reactant, product, and TS geometries
and frequencies were computed at B3LYP-D3(BJ)/def2-SVP, followed by
B3LYP-D3(BJ)/def2-TZVP single-point energies using the Solvation Model based on Density (SMD) with water at 298.15~K and a
1~M standard state. Its target is the activation free energy
$\Delta G^\ddagger=G_{\mathrm{TS}}-\sum_iG_{R_i}$, where each species free
energy combines the final single-point energy with the released thermal
correction. We follow the source's alternative-reactant selection and retain
an audited conservative view of 5,249 profiles after treating 20
product-connectivity cases as traceable QC exclusions. We do not claim an
independent frequency or IRC revalidation of the source calculations.

\paragraph{Label fidelity and benchmark preparation.}
Because reference states, corrections, and TS-validation standards differ,
absolute errors across datasets do not rank chemical difficulty or label
accuracy. Preparation and label-fidelity audits are in
Appendix~\ref{app:dataset-audits}.

\section{Benchmarking Reaction Representation Learning}
\label{sec:benchmark-protocol}

\subsection{Prediction tasks and evaluation metrics}
\label{sec:benchmark-metrics}

The benchmark distinguishes direct TS predictive value from the value of
TS-informed learning under endpoint-conditioned deployment. Direct
prediction compares RP and reference-TS RPTS inputs. Encoder-transfer
evaluation compares RP-pretrained and RPTS-pretrained predictors under
RP-only adaptation and inference. Generated-TS evaluation supplies an
endpoint-derived structure estimate to a frozen RPTS predictor and compares
its predictions with encoder transfer and reference-TS prediction.

For $N$ test reactions, let $e_i=|\widehat y_i-y_i|$. We report five
lower-is-better metrics:
\begin{align}
\mathrm{MAE} &= \frac{1}{N}\sum_{i=1}^{N}e_i,
&
\mathrm{MAPE} &= \frac{100}{N}\sum_{i=1}^{N}\frac{e_i}{|y_i|},\\
q_\tau &= \frac{100}{N}\sum_{i=1}^{N}\mathbf{1}[e_i>\tau],
&
\tau &\in\{3,5,10\}\ \mathrm{kcal/mol}.
\end{align}
MAE measures absolute error in kcal/mol and is the primary main-text metric.
MAPE measures relative error as a percentage and is sensitive to labels near
zero. The three $q_\tau$ values report the percentage of reactions exceeding
each absolute-error tolerance, exposing tail behavior that an average alone
can obscure. We choose thresholds of 3, 5, and 10~kcal/mol to provide chemically
interpretable error scales. The 3~kcal/mol threshold is comparable to the
barrier for internal rotation in ethane, approximately 5~kcal/mol is
characteristic of an ordinary hydrogen bond, and 10~kcal/mol represents the
energy scale of strong hydrogen bonds
\citep{pitzer1983ethane,perrin1997strong}.
These values serve only as reference scales for prediction errors and do not
imply that each error corresponds to a specific physical interaction. The
implementation uses the original labels without an epsilon
in MAPE. Complete five-metric results accompany the main MAE comparisons in
Appendix~\ref{app:full-results}.

\subsection{Data partitions}

\paragraph{Grouped-random partitions.}
The primary evaluation uses the same 80/10/10 partitions constructed
over dataset-specific endpoint-pair groups. Within each dataset, an endpoint-pair group collects all records sharing the same reactant and product identities. Assigning the entire group to one partition prevents alternative transition states, conformers, or duplicate channels of the same endpoint transformation from leaking across training, validation, and test sets. This strategy does not
enforce disjoint reactant molecules, scaffolds, or reaction families.

\paragraph{Depth-1 reaction-family partition.}
To evaluate transfer to unseen local reaction families, we additionally define
a depth-1 endpoint-edit-family split. The family key includes atoms and bonds
that change between mapped reactants and products, their immediate neighbors
in either endpoint, and the connecting boundary bonds. Reactions connected by a
shared family or same endpoint pair are assigned together, preventing
family and endpoint-pair crossings. The construction is audited on all four
dataset sources, while predictive evaluation is currently reported only for
Grambow Unified.

Appendix~\ref{app:dataset-audits} provides dataset-specific grouping rules,
split counts, leakage checks, and machine-readable assignments.

\section{TS-Informed Learning and Deployment}
\label{sec:method}

\begin{figure}[th]
    \centering
    \includegraphics[width=0.98\textwidth]{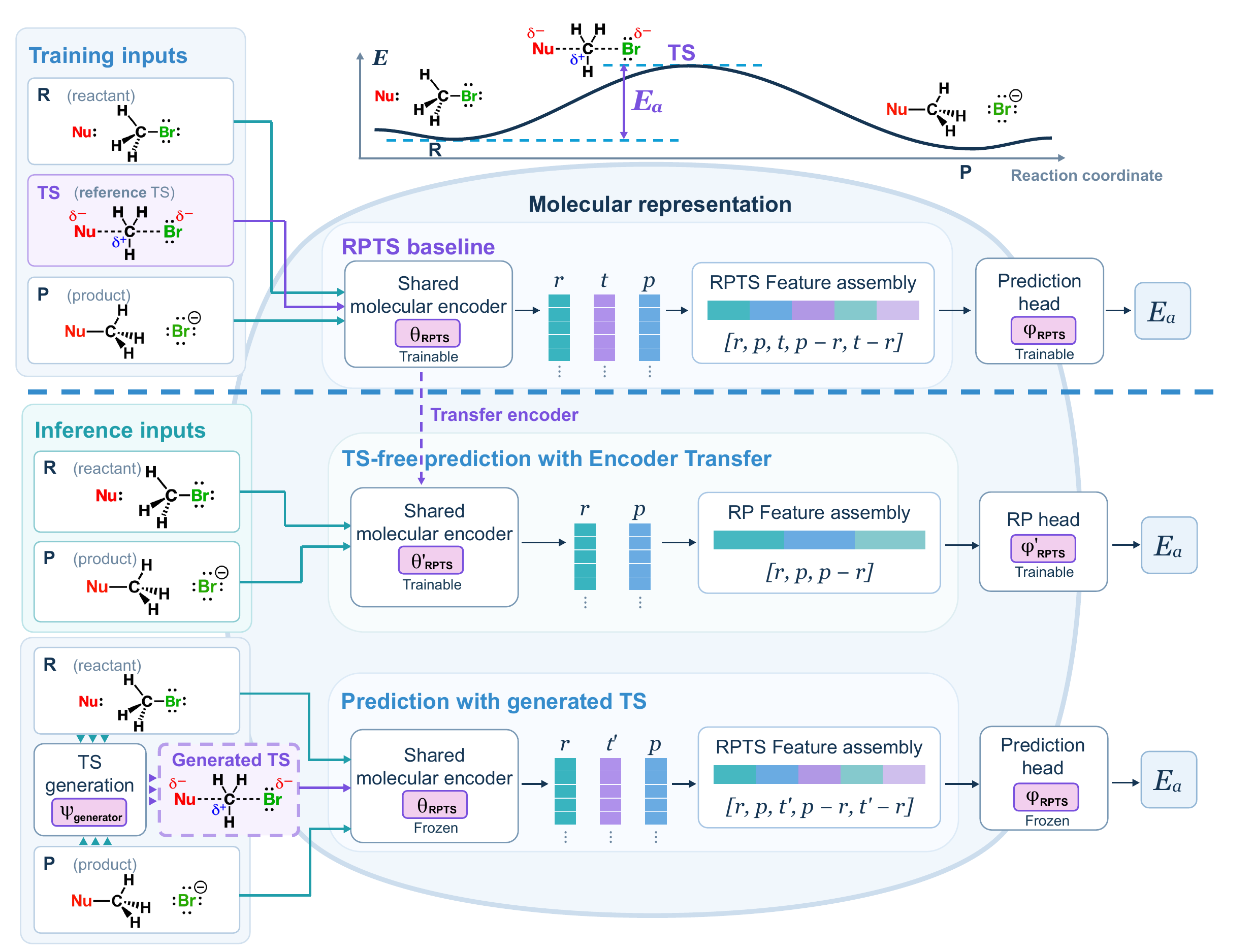}
    \caption{TS-informed learning and two deployment strategies. The RPTS
    predictor learns a shared molecular encoder and prediction head from
    reactant, product, and reference TS structures. Encoder transfer adapts
    the RPTS encoder within an RP predictor while retaining the trained RP
    parent's head. Generated-TS prediction supplies an endpoint-derived TS
    estimate to the original RPTS encoder and head, retaining their
    normalization and freezing all components.}
    \label{fig:method-overview}
\end{figure}

\subsection{Shared molecular encoding}

Let \(E_\theta\) map each molecular graph to a fixed-dimensional molecular embedding using a permutation-invariant readout over its atoms. At the reaction level, we sum the embeddings of all molecular components within each reaction side:
\begin{equation}
r=\sum_{R_i\in R}E_\theta(R_i),\qquad
p=\sum_{P_j\in P}E_\theta(P_j),\qquad
t=E_\theta(T).
\end{equation}
The same encoder parameters are used for every state. This shared interface is
the only architectural requirement of the method and allows the same chemical
feature extractor to be reused after the TS input is removed.

\subsection{RPTS pretraining}

The pretraining representation combines absolute state embeddings with
endpoint- and TS-relative differences:
\begin{equation}
q_{\RPTSview}=[r,p,t,p-r,t-r].
\end{equation}
A prediction head $H_\phi$ is trained with the dataset's ground-truth barrier
labels,
\begin{equation}
(\theta^{\star},\phi^{\star})=
\arg\min_{\theta,\phi}\sum_n
\mathcal{L}\!\left(H_\phi(q_{\RPTSview}^{(n)}),y^{(n)}\right).
\end{equation}
This objective is task-aligned supervised pretraining: TS geometry is coupled
to the downstream barrier target rather than introduced through an auxiliary
reconstruction loss.

\subsection{Deployment through encoder transfer}

RPTS pretraining produces an encoder \(E_{\theta^\star}\) and an RPTS prediction head \(H_{\phi^\star}\). We discard \(H_{\phi^\star}\) and use \(E_{\theta^\star}\) to replace the encoder of a trained, same-seed RP parent, while retaining the parent's RP head \(H_{\psi^{\mathrm{RP}}}\) and other non-encoder parameters. The resulting endpoint-only model is initialized as
\[
(\theta_0^{\mathrm{down}},\psi_0^{\mathrm{down}})
=(\theta^\star,\psi^{\mathrm{RP}})
\]and jointly fine-tuned using
\[
q_{\mathrm{RP}}=[r,p,p-r],\qquad
\widehat y=H_\psi(q_{\mathrm{RP}}).
\]
The full endpoint model, including the inherited RP head and the transferred
encoder, is fine-tuned. We refer to this pipeline as \textbf{RPTS-pretrained} (A1).
The matched \textbf{RP-pretrained} control (A0) continues training from the complete
RP parent without replacing its encoder. Both branches begin with identical
non-encoder parameters and use the same downstream architecture, split, seeds,
and adaptation budget. Their comparison tests the benefit of RPTS rather than
RP encoder initialization under this shared adaptation protocol.

\subsection{Deployment through generated TS}
\label{sec:generated-ts}

An alternative is to generate a TS estimate from the endpoints and use it
with the trained RPTS predictor. Let $G_{\psi_{\mathrm{generator}}}$ denote a TS generator with pretrained
parameters $\psi_{\mathrm{generator}}$:
\begin{equation}
\widehat T=G_{\psi_{\mathrm{generator}}}(R,P),\qquad
\widehat y=F_{\mathrm{RPTS}}(R,P,\widehat T).
\end{equation}
Here, $F_{\mathrm{RPTS}}$ retains the encoder $E_{\theta^\star}$, prediction
head $H_{\phi^\star}$, and normalization learned during RPTS pretraining.
The generated structure replaces $T$ in the RPTS representation, with
$\widehat t=E_{\theta^\star}(\widehat T)$ and
$q_{\mathrm{RPTS}}=[r,p,\widehat t,p-r,\widehat t-r]$.
We instantiate $G_{\psi_{\mathrm{generator}}}$ using React-OT \citep{duan2025reactot} and TS-DFM
\citep{luo2026tsdfm}. The generator and RPTS predictor remain frozen during
this composition.

\section{Experiments}
\label{sec:experiments}
\raggedbottom

\subsection{Experimental Design}
\label{sec:experimental-setup}

\noindent\textbf{Evaluation of TS information value and deployment.}
We test how much TS structures improve direct barrier prediction and
whether encoder pretraining transfers this benefit to endpoint-only
prediction across datasets and encoder architectures. We also test whether
generated TS structures allow an RPTS predictor to improve on encoder transfer.
Across four datasets, we evaluate SchNet-1M, PaiNN, DimeNet++, GemNet-T,
ClofNet, and MACE using the shared reaction-state aggregation interface in
Section~\ref{sec:method}. Directly trained RP and RPTS predictors measure
the value of TS access for each dataset--encoder pair. To evaluate transfer,
RP-pretrained continues the complete trained RP parent, while
RPTS-pretrained replaces only its encoder with the same-seed RPTS encoder
before adaptation. Both descendants share the RP architecture and initial
non-encoder parameters and predict from endpoints alone. Direct RPTS
prediction uses the true TS at inference. On the 1,198 Grambow
grouped-random test reactions, we evaluate generated-TS prediction using
React-OT and TS-DFM with each of the six RPTS encoders. Table~\ref{tab:pretraining-mae-comparisons}
compares A0, A1, the two generated-TS variants, and reference-TS prediction.
The remaining cross-dataset transfer results are in Appendix~\ref{app:full-results}.
Generation settings are specified in Appendix~\ref{app:generated-ts-settings}.

\noindent\textbf{Reaction-family generalization.}
We test whether the benefits of both deployment strategies persist for
unseen local reaction families, beyond the grouped-random setting.
We evaluate Grambow Unified on the depth-1 endpoint-edit-family split in
Section~\ref{sec:benchmark-protocol}, which separates reaction centers and
their first-shell local environments across partitions. The split contains
9,569 training, 1,196 validation, and 1,196 test reactions. We repeat the
RP, RPTS, RP-pretrained, RPTS-pretrained, and generated-TS comparisons for the six
encoders in the primary matrix: SchNet-1M, PaiNN, DimeNet++, GemNet-T,
ClofNet, and MACE. Although the shared family construction has been audited for all
four dataset source populations, predictive generalization is evaluated
only on Grambow.

\noindent\textbf{Generalization across Pretraining Strategies for Encoder Transfer.}
We test whether including TS structures also benefits other representation
pretraining strategies, rather than only our barrier-supervised strategy.
On Grambow Unified with ClofNet fixed, we pair RP and RPTS pretraining under
CoordDenoise, GeoSSL-DDM, EMPP-l1, C-FREE-Norm, and Energy-Referenced. The first
four use structural self-supervision; Energy-Referenced uses state-energy
targets after training-only elemental-reference subtraction. Both branches
within each objective use the same training reactions. We discard the
pretext head and transfer the encoder into an RP predictor whose other
parameters come from the same-seed RP parent. Table~\ref{tab:grambow-objectives}
compares RP and RPTS within each objective; adaptations and training budgets
are specified in Appendix~\ref{app:objective-adaptations}.

\noindent\textbf{Comparison with Established Barrier-Prediction Methods.}
We assess whether the two deployment strategies are competitive
with established endpoint-only barrier predictors, beyond improvements
over the RP control. The Grambow comparison includes MFP and DRFP with random forests,
B$^2$R$^2_\ell$ with kernel ridge regression, RXNFP, Graph2Ea/EGAT, and EquiReact(our implementation) 
(Section~\ref{sec:related-work}). All six methods use endpoint information
without TS generation. We compare them with ClofNet-based A1 and both
generated-TS variants on the same grouped-random test set
(Appendix~\ref{app:external-comparison}). Training settings, checkpoint selection,
and statistical reporting for the experiments are provided in
Appendix~\ref{app:implementation}.

\subsection{Results and analysis}
\label{sec:results}

\textbf{Observation 1: Direct TS access provides substantial predictive value.}
Table~\ref{tab:direct-ts-mae} compares RP and RPTS prediction across all 24
dataset--encoder pairs. Providing the true TS at inference lowers mean MAE in
every case, showing that TS structures contain predictive information not fully
captured by reactant and product endpoints alone.

\begin{table}[H]
\centering
\caption{Direct TS information across four datasets. RP and RPTS are
three-seed mean test MAEs in kcal/mol, and
$\Delta_{\mathrm{TS}}=M(\mathrm{RP})-M(\mathrm{RPTS})$. Positive differences
indicate lower error with direct TS access; RPTS uses a true TS at inference.}
\label{tab:direct-ts-mae}
\scriptsize
\setlength{\tabcolsep}{1.8pt}
\renewcommand{\arraystretch}{0.95}
\begin{tabular}{@{}l*{12}{c}@{}}
\toprule
& \multicolumn{3}{c}{Grambow Unified}
& \multicolumn{3}{c}{RGD1 Core}
& \multicolumn{3}{c}{DORTS}
& \multicolumn{3}{c}{Cyclo-23-TS} \\
\cmidrule(lr){2-4}\cmidrule(lr){5-7}\cmidrule(lr){8-10}\cmidrule(lr){11-13}
Encoder & RP & RPTS & $\Delta_{\mathrm{TS}}$
& RP & RPTS & $\Delta_{\mathrm{TS}}$
& RP & RPTS & $\Delta_{\mathrm{TS}}$
& RP & RPTS & $\Delta_{\mathrm{TS}}$ \\
\midrule
SchNet-1M & 11.698 & 4.287 & 7.411 & 11.084 & 4.575 & 6.509 & 5.208 & 3.865 & 1.343 & 2.827 & 2.281 & 0.546 \\
PaiNN & 10.826 & 3.588 & 7.238 & 11.777 & 4.460 & 7.317 & 5.648 & 3.889 & 1.760 & 2.706 & 2.116 & 0.590 \\
DimeNet++ & 11.541 & 3.613 & 7.928 & 10.863 & 4.349 & 6.514 & 5.299 & 3.425 & 1.874 & 3.289 & 1.808 & 1.481 \\
GemNet-T & 11.943 & 3.708 & 8.235 & 11.301 & 4.185 & 7.116 & 5.093 & 3.565 & 1.528 & 2.539 & 1.768 & 0.771 \\
ClofNet & 8.591 & 3.477 & 5.115 & 9.657 & 4.115 & 5.541 & 4.776 & 3.424 & 1.352 & 2.760 & 1.963 & 0.797 \\
MACE & 9.181 & 3.172 & 6.009 & 10.243 & 4.141 & 6.103 & 4.965 & 3.245 & 1.721 & 2.395 & 1.338 & 1.057 \\
\bottomrule
\end{tabular}
\end{table}

\textbf{Observation 2: Both deployment strategies improve endpoint-conditioned
prediction, with additional gains from generated TS on Grambow.}
Appendix~\ref{app:full-results} shows that RPTS-pretrained models
lower endpoint-only mean MAE in all 24 dataset--encoder comparisons. These transferred gains
are consistently smaller than the corresponding direct-TS gains and are not
statistically supported for every dataset--encoder pair.
Table~\ref{tab:pretraining-mae-comparisons} compares the two deployment
strategies on Grambow. Generated-TS prediction with either React-OT or
TS-DFM achieves lower mean MAE than A1 for all six encoders. Reductions
relative to A1 range from 0.273 to 6.311~kcal/mol with React-OT and from
1.138 to 6.646~kcal/mol with TS-DFM. Supplying generated structures to the
trained RPTS predictor therefore yields additional predictive gains beyond
encoder transfer in this setting.
The comparison shows that generated-TS prediction recovers more of the
predictive gain from direct TS access than encoder transfer. This difference
may arise from how the two strategies use TS-informed learning. Encoder
transfer relies on molecular representations of R/P without access to TS
geometry, whereas generated-TS prediction supplies an explicit estimate of
this geometry to the original RPTS encoder and prediction head.
For an external comparison, RPTS-pretrained ClofNet reaches
$8.050\pm0.329$~kcal/mol, compared with $10.870\pm0.003$~kcal/mol for the
strongest external baseline, MFP with a random forest.
Both generated-TS variants with ClofNet also have lower mean MAE than all
six external predictors (Appendix~\ref{app:external-comparison}).

\begin{table}[H]
\centering
\caption{Deployment strategies on the Grambow grouped-random test set (1,198 reactions).
Entries are barrier MAE in kcal/mol, mean $\pm$ sample SD over three
predictor seeds. A0 is RP continuation; A1 is encoder transfer.
React-OT and TS-DFM supply generated TS structures to an RPTS predictor.
Bold marks the lowest endpoint-conditioned mean within each row.}
\label{tab:pretraining-mae-comparisons}
\scriptsize
\setlength{\tabcolsep}{3pt}
\begin{tabular}{@{}lccccc@{}}
\toprule
& \shortstack{RP\\continuation} & \shortstack{Encoder\\transfer} &
\multicolumn{2}{c}{Generated-TS prediction} & \shortstack{Reference-TS\\prediction} \\
\cmidrule(lr){4-5}
Encoder & A0 & A1 & React-OT & TS-DFM & Reference TS \\
\midrule
SchNet-1M & $11.569\pm0.294$ & $10.674\pm0.171$ & $5.073\pm0.189$ & $\mathbf{4.989\pm0.176}$ & $4.287\pm0.166$ \\
PaiNN & $10.703\pm0.262$ & $9.875\pm0.072$ & $4.831\pm0.051$ & $\mathbf{4.653\pm0.052}$ & $3.588\pm0.047$ \\
DimeNet++ & $11.545\pm0.209$ & $11.510\pm0.567$ & $5.199\pm0.213$ & $\mathbf{4.863\pm0.244}$ & $3.613\pm0.237$ \\
GemNet-T & $11.758\pm0.265$ & $11.177\pm0.029$ & $4.932\pm0.017$ & $\mathbf{4.724\pm0.054}$ & $3.708\pm0.076$ \\
ClofNet & $8.614\pm0.075$ & $8.050\pm0.329$ & $7.679\pm0.236$ & $\mathbf{6.912\pm0.223}$ & $3.477\pm0.039$ \\
MACE & $9.073\pm0.245$ & $8.443\pm0.306$ & $8.170\pm0.698$ & $\mathbf{7.235\pm0.602}$ & $3.172\pm0.029$ \\
\bottomrule
\end{tabular}
\end{table}

\textbf{Observation 3: Both deployment strategies retain their benefits on unseen
local reaction families in the Grambow stress test.}
The family key includes the R/P reaction-edit center and its first-shell
local environment, so test reactions have unseen depth-1 endpoint-edit
families rather than merely unseen endpoint-pair IDs. For all six encoders, direct TS access and RPTS
pretraining each lower mean MAE on this split
(Table~\ref{tab:grambow-family-absolute}).
Table~\ref{tab:grambow-family-generalization} shows that both generated-TS
variants also improve on A1 for every encoder on the unseen-family test
set. Mean MAE reductions range from 1.077 to 6.784~kcal/mol with React-OT
and from 2.001 to 6.945~kcal/mol with TS-DFM. The advantage over encoder
transfer thus persists across the six architectures on this split.

\begin{table}[H]
\centering
\caption{Deployment strategies on the Grambow unseen depth-1 reaction-family test set (1,196 reactions).
Entries are barrier MAE in kcal/mol, mean $\pm$ sample SD over three
predictor seeds. A0 is RP continuation; A1 is encoder transfer.
React-OT and TS-DFM supply generated TS structures to an RPTS predictor.
Bold marks the lowest endpoint-conditioned mean within each row.}
\label{tab:grambow-family-generalization}
\scriptsize
\setlength{\tabcolsep}{3pt}
\begin{tabular}{@{}lccccc@{}}
\toprule
& \shortstack{RP\\continuation} & \shortstack{Encoder\\transfer} &
\multicolumn{2}{c}{Generated-TS prediction} & \shortstack{Reference-TS\\prediction} \\
\cmidrule(lr){4-5}
Encoder & A0 & A1 & React-OT & TS-DFM & Reference TS \\
\midrule
SchNet-1M & $13.614\pm0.347$ & $13.158\pm0.203$ & $7.270\pm0.067$ & $\mathbf{7.239\pm0.059}$ & $6.390\pm0.069$ \\
PaiNN & $13.188\pm0.173$ & $12.497\pm0.078$ & $6.544\pm0.136$ & $\mathbf{6.418\pm0.074}$ & $5.248\pm0.041$ \\
DimeNet++ & $13.987\pm0.292$ & $13.230\pm0.058$ & $6.579\pm0.249$ & $\mathbf{6.431\pm0.136}$ & $5.180\pm0.084$ \\
GemNet-T & $14.046\pm0.195$ & $13.555\pm0.103$ & $6.771\pm0.088$ & $\mathbf{6.609\pm0.070}$ & $5.516\pm0.023$ \\
ClofNet & $11.054\pm0.135$ & $10.304\pm0.129$ & $9.227\pm0.123$ & $\mathbf{8.304\pm0.215}$ & $4.912\pm0.132$ \\
MACE & $11.877\pm0.233$ & $11.810\pm0.345$ & $6.428\pm0.275$ & $\mathbf{6.317\pm0.210}$ & $4.943\pm0.067$ \\
\bottomrule
\end{tabular}
\end{table}

\textbf{Observation 4: TS-informed encoder transfer generalizes across
pretraining objectives.}
Table~\ref{tab:grambow-objectives} shows that TS-informed pretraining lowers
mean endpoint-only MAE under all five additional objectives. These results
extend the benefit of TS-informed encoder transfer beyond barrier-supervised
pretraining to both structural self-supervision and state-energy supervision,
supporting its applicability across different representation-learning objectives.

\begin{table}[H]
\centering
\caption{Generality across pretraining objectives on Grambow Unified.
Endpoint-only MAE in kcal/mol, mean $\pm$ sample SD over three seeds.
All methods use ClofNet and inherit the same-seed RP parent outside the
encoder. Bold marks the lower mean within each pair. The task-aligned
comparison is reported in Table~\ref{tab:pretraining-mae-comparisons}.}
\label{tab:grambow-objectives}
\small
\setlength{\tabcolsep}{8pt}
\begin{tabular}{@{}lcc@{}}
\toprule
Method & RP pretraining & RPTS pretraining \\
\midrule
CoordDenoise & $7.871\pm0.110$ & $\mathbf{7.711\pm0.171}$ \\
GeoSSL-DDM & $7.820\pm0.181$ & $\mathbf{7.705\pm0.246}$ \\
EMPP-l1 & $7.792\pm0.084$ & $\mathbf{7.753\pm0.074}$ \\
C-FREE-Norm & $7.982\pm0.066$ & $\mathbf{7.978\pm0.186}$ \\
Energy-Referenced & $7.665\pm0.134$ & $\mathbf{7.594\pm0.267}$ \\
\bottomrule
\end{tabular}
\end{table}

\FloatBarrier

\section{Limitations and Conclusion}

\paragraph{Limitations.}
The benchmark evaluates reaction representations through barrier prediction
on four small-molecule datasets. It does not cover explicit homogeneous
catalysts, heterogeneous surfaces, or biomacromolecular reactions in protein
environments. The evidence therefore does not establish transfer to those
systems or to other reaction-learning tasks. TS acquisition remains a
training-data cost, and deployment assumes three-dimensional endpoint
structures. Electronic, zero-point-corrected, and free-energy barriers retain
their dataset-specific meanings. Predictive evaluation on unseen depth-1
reaction families is currently limited to Grambow Unified.

Positive matched gains demonstrate useful changes in the learned
representation without identifying the specific geometric or electronic
features transferred.

\paragraph{Conclusion.}
We introduced \methodname{} to study the predictive value of TS structures
and their use in endpoint-conditioned barrier prediction. Across four datasets
and six encoders, direct TS access consistently lowers mean MAE. Encoder
transfer retains part of this benefit and extends across pretraining objectives.
Generated-TS prediction achieves lower mean MAE than encoder
transfer under both grouped-random and unseen-family splits. Together, these
results support representation transfer and structural generation as two
effective ways to exploit TS-informed learning.

\section*{LLM Usage Statement}

We used OpenAI Codex to assist with drafting and editing the manuscript,
improving the clarity of the presentation, and preparing the 
\LaTeX{} typesetting and layout. We also used OpenAI Codex to review
research code and identify potential implementation issues or inconsistencies.

We reviewed all AI-assisted text, formatting, and code suggestions before use.
Generative AI models did not directly generate any experimental data or
reported numerical results. We take responsibility for the final content of
the manuscript and for all code, analyses, and results reported in this work.

\appendix
\clearpage
\section{Dataset Descriptions and Audits}
\label{app:dataset-audits}

The four datasets play the same benchmark role but differ in chemistry,
reference state, TS validation, and barrier definition. Consequently, all
model comparisons and paired differences are computed within a dataset. The
counts below refer to the audited views used by this work rather than every
record in the corresponding source release.

\subsection{Grambow Unified}

Grambow Unified contains gas-phase CHNO reactions derived from GDB-7.
Single-ended growing-string searches propose pathways, followed by
$\omega$B97X-D3/def2-TZVP stationary-point refinement and harmonic analysis.
The retained target includes the released harmonic zero-point-energy
correction. The benchmark view contains 11,961 complete R/P/TS records
\citep{grambow_reactants_2020}.

\subsection{RGD1 v9 Core}

RGD1 contains CHNO model reactions constructed around reactive centers. Its
YARP workflow combines conformer sampling, low-level pathway and IRC checks,
and B3LYP-D3/TZVP refinement. The corrected v9 manifest contains 176,898
label-complete channel records. Our experiments use its 93,815-record
single-channel Core subset without reassigning its frozen splits. The target
is the forward electronic barrier
\citep{zhao_comprehensive_2023,zhao2023rgd1v9data}.

\subsection{DORTS}

DORTS begins from 255 organic reaction templates and uses low-level TS
optimization and IRC validation before high-level single-point annotation.
Our target is the released TS-minus-reactant electronic single-point energy,
without a ZPE or thermal correction. After completeness and neutral
closed-shell endpoint audits, the benchmark view contains 8,142 complete
R/P/TS records. We construct reaction-level grouped partitions rather than
reuse the source conformer allocation
\citep{ren_reactive_2026,ren2025dortsdata}.

\subsection{Cyclo-23-TS}

Cyclo-23-TS contains solution-phase $[3+2]$ cycloaddition profiles. The target
is the published activation free energy relative to separated reactants at
298.15~K and a 1~M standard state. Following the source alternative-reactant
rule and a conservative connectivity and label-consistency audit, the
benchmark view contains 5,249 records \citep{stuyver2023cyclo23}. The fixed
record list and audit implementation will accompany the code release.

\subsection{Energy-label distributions}

\begin{figure*}[ht]
\centering
\begin{tabular}{cc}
\includegraphics[width=0.47\textwidth]{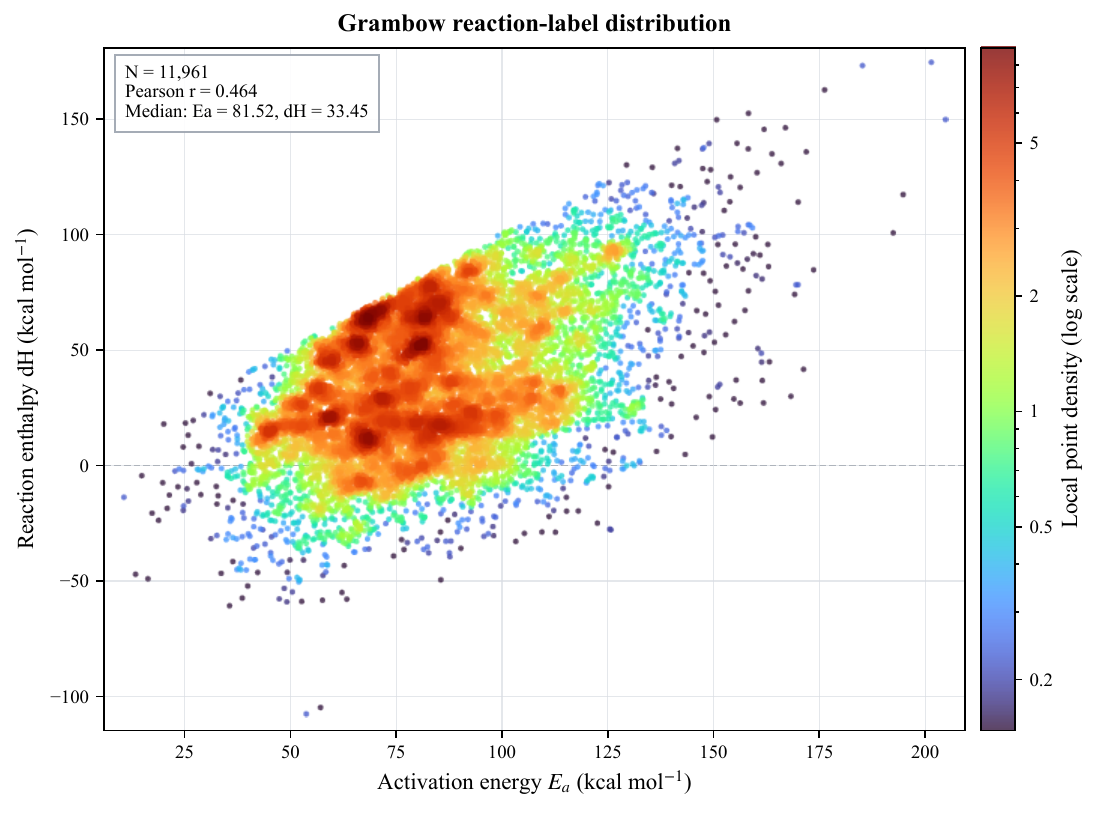} &
\includegraphics[width=0.47\textwidth]{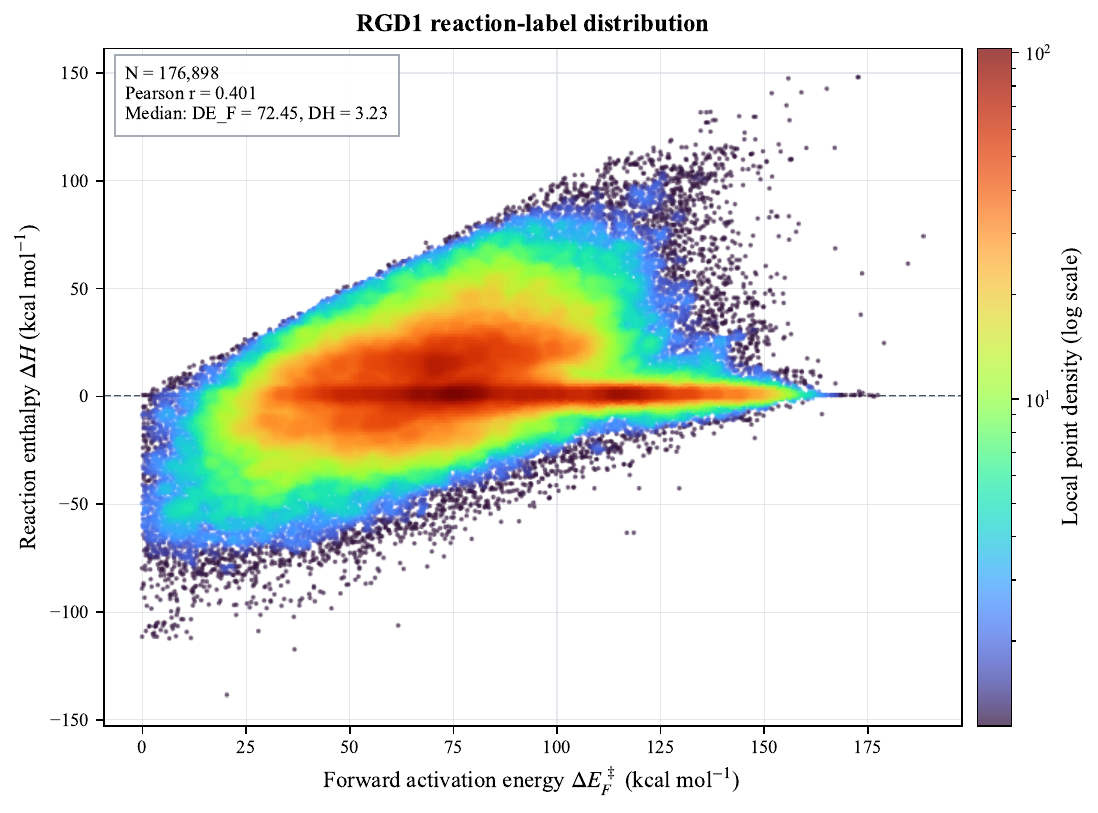} \\
\includegraphics[width=0.47\textwidth]{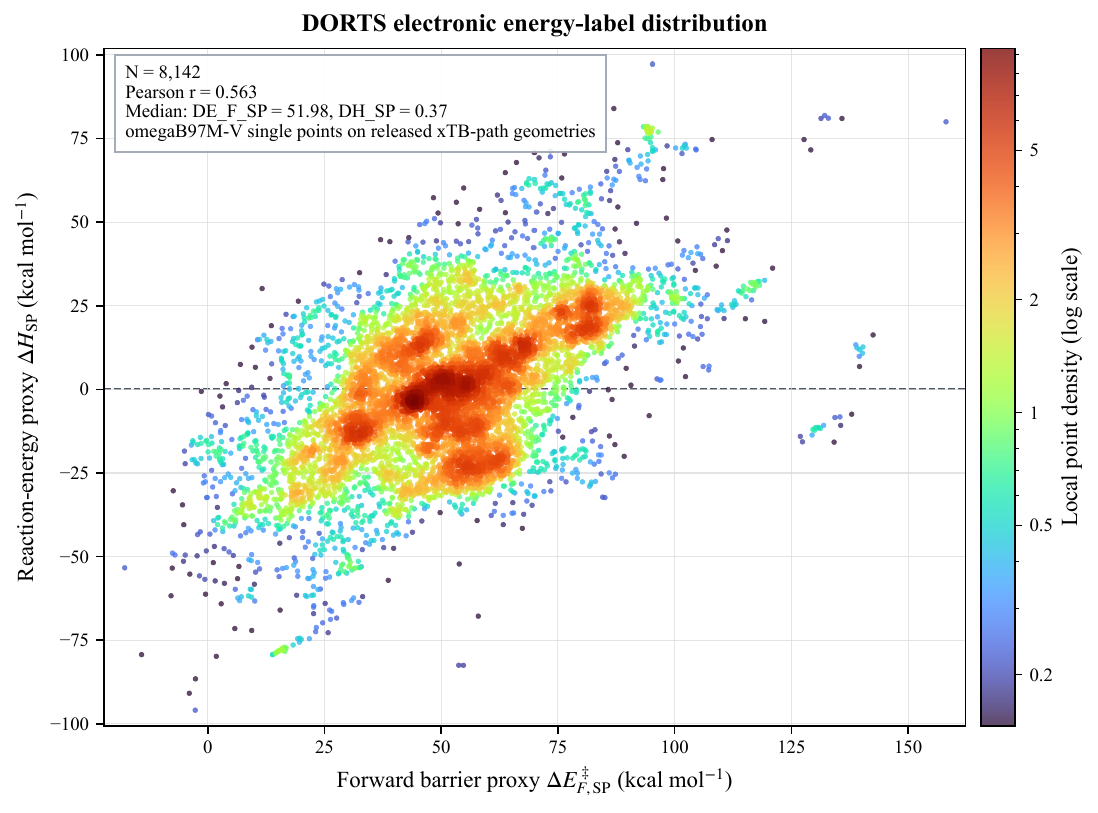} &
\includegraphics[width=0.47\textwidth]{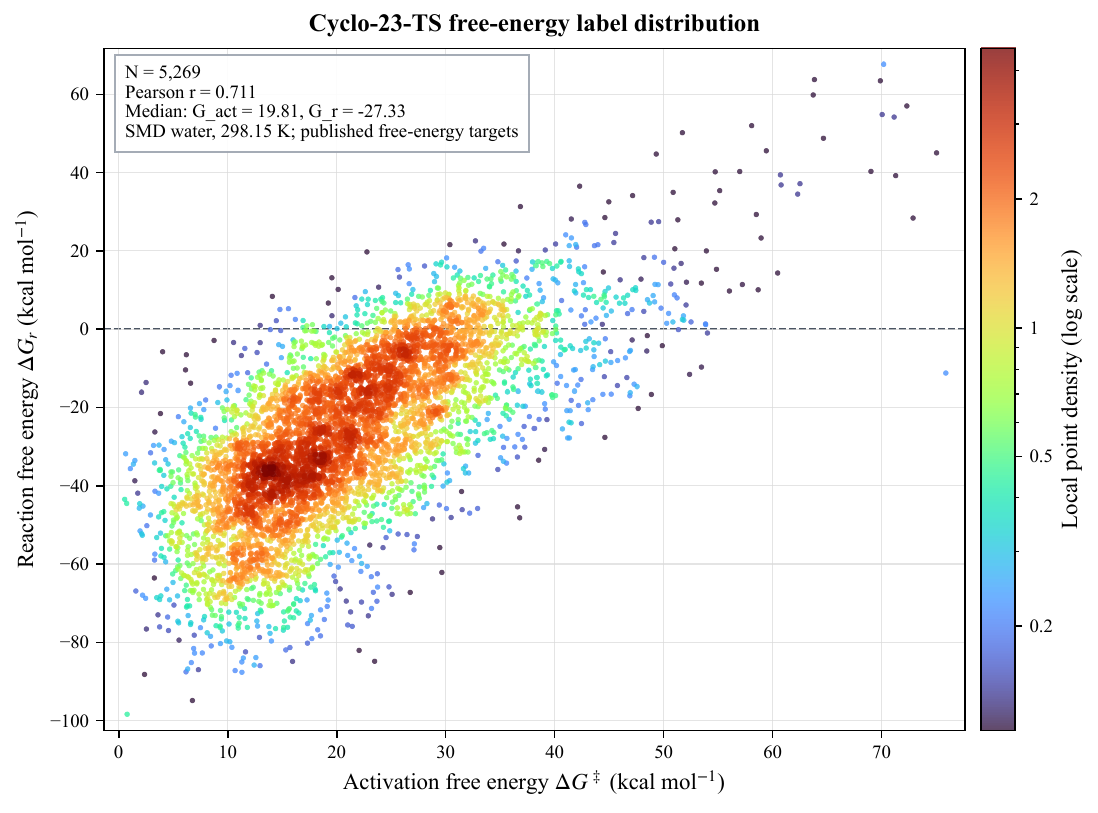}
\end{tabular}
\caption{Dataset-specific joint distributions of activation barriers and
reaction-energy quantities. From upper left: Grambow Unified, RGD1, DORTS, and
Cyclo-23-TS. The RGD1 panel describes the full audited source population,
not solely the single-channel Core subset used for prediction.}
\label{fig:dataset-distributions}
\end{figure*}

Figure~\ref{fig:dataset-distributions} shows the paired barrier and reaction-
energy distributions used to audit the four sources. The axes retain the
dataset-specific energy definitions; the panels should not be interpreted as
measurements at a common electronic-structure level.

\subsection{Grouped splits and leakage control}

The nominal train/validation/test allocation is 80/10/10. Table~\ref{tab:frozen-splits}
reports the actual evaluated populations, not rounded percentages. A direct
recount of the frozen manifests finds unique record IDs and no group crossing
in any of the four evaluated views.

\begin{table}[htbp]
\centering\small
\caption{Frozen evaluated partitions and grouping audit. ``Crossing'' counts
groups represented in more than one partition, not chemically related reactions.}
\label{tab:frozen-splits}
\begin{tabular}{@{}lrrrrr@{}}
\toprule Dataset & Train & Validation & Test & Groups & Crossing \\
\midrule
Grambow Unified & 9,604 & 1,159 & 1,198 & 11,961 & 0 \\
RGD1 v9 Core & 75,053 & 9,381 & 9,381 & 93,815 & 0 \\
DORTS & 6,496 & 819 & 827 & 8,066 & 0 \\
Cyclo-23-TS & 4,182 & 525 & 542 & 5,237 & 0 \\
\bottomrule
\end{tabular}
\end{table}

\paragraph{Dataset-specific grouping and allocation.}
Grambow and Cyclo-23-TS use directed canonical reactant--product endpoint-pair
groups. DORTS uses direction-invariant endpoint-pair groups after removing atom
maps and retaining explicit hydrogen and stereochemical information. RGD1
links source reaction identities that share a direction-invariant endpoint
pair and allocates the resulting connected groups together. Each group is
assigned as a unit to one partition. For RGD1, grouping is performed before
the single-channel Core subset is selected. Fixed assignments and the
construction materials are indexed through the reproduction entry point
in Appendix~\ref{app:materials}.

\paragraph{Identity and reconstruction materials.}
The reproduction package indexes fixed reaction identifiers, group
assignments, partitions, filtering records, and leakage checks for the
evaluated populations. Exact file
identifiers and integrity metadata are kept with the machine-readable
materials; Appendix~\ref{app:materials} distinguishes metric reproduction,
checkpoint replay, and training reconstruction.

\paragraph{What the leakage checks do and do not establish.}
No stored endpoint-pair group crosses partitions. This does not establish
reactant-molecule, reaction-family, or scaffold disjointness. In particular,
the Cyclo audit finds 651 reactant-pair groups spanning partitions despite
zero directed endpoint-pair crossings. The split is therefore not an OOD
evaluation. Benchmark predictor pretraining inputs are restricted to
outer-training records, and normalization uses training-only statistics;
validation selects predictor checkpoints, not test performance. The separate Grambow depth-1
endpoint-edit-family split assigns 9,569/1,196/1,196 records to
train/validation/test, with no family, endpoint-pair, or leakage-component
crossing. It supports the Grambow-only unseen-family evaluation in
Table~\ref{tab:grambow-family-generalization}; the other datasets have not
been evaluated under this split.

\section{Complete Results}
\label{app:full-results}

The following tables report the complete manuscript-scope benchmark and paired
pretraining results for the six encoders evaluated in the main text.
RP and RPTS quantify the value of direct TS access. RP-pretrained and
RPTS-pretrained share the endpoint-only architecture and inference contract.
The intended intervention replaces only the initial encoder; the Cyclo-23-TS
DimeNet++ optimization exception is explicitly documented in
Appendix~\ref{app:optimization}. RPTS-pretrained uses R/P/TS during pretraining,
not TS-only input. In every table, SchNet denotes the approximately
one-million-parameter encoder; the earlier small-SchNet runs are retained
separately as a capacity ablation.

\begingroup\scriptsize
\setlength{\tabcolsep}{1.6pt}
\renewcommand{\arraystretch}{1.05}
\begin{longtable}{@{}lllccccc@{}}
\caption{Grambow Unified benchmark and paired pretraining results over three seeds. MAE is in kcal/mol; all other metrics are percentages; lower is better. RPTS is a non-deployable oracle, whereas RP-pretrained and RPTS-pretrained use only reactants and products at inference. SchNet denotes SchNet-1M.}\label{tab:tsirl-grambow-absolute}\\
\toprule
Encoder & Role & Method & MAE $\downarrow$ & MAPE $\downarrow$ & $q_3\downarrow$ & $q_5\downarrow$ & $q_{10}\downarrow$ \\
\midrule\endfirsthead
\toprule
Encoder & Role & Method & MAE $\downarrow$ & MAPE $\downarrow$ & $q_3\downarrow$ & $q_5\downarrow$ & $q_{10}\downarrow$ \\
\midrule\endhead
\midrule\multicolumn{8}{r}{Continued on next page}\\\endfoot
\bottomrule\endlastfoot
SchNet & Benchmark & RP & $11.698 \pm 0.160$ & $14.684 \pm 0.129$ & $82.053 \pm 2.871$ & $69.839 \pm 3.134$ & $45.910 \pm 2.628$ \\
 & Benchmark & RPTS & $4.287 \pm 0.166$ & $5.215 \pm 0.223$ & $43.962 \pm 3.294$ & $26.906 \pm 2.463$ & $10.462 \pm 0.482$ \\
 & Pretraining & RP-pretrained & $11.569 \pm 0.294$ & $14.394 \pm 0.512$ & $79.104 \pm 2.382$ & $67.891 \pm 2.451$ & $43.378 \pm 2.809$ \\
 & Pretraining & RPTS-pretrained & $10.674 \pm 0.171$ & $13.198 \pm 0.187$ & $76.127 \pm 2.107$ & $62.493 \pm 1.822$ & $38.203 \pm 1.064$ \\
\midrule
PaiNN & Benchmark & RP & $10.826 \pm 0.204$ & $13.459 \pm 0.344$ & $78.464 \pm 1.530$ & $65.748 \pm 1.551$ & $40.178 \pm 1.383$ \\
 & Benchmark & RPTS & $3.588 \pm 0.047$ & $4.378 \pm 0.058$ & $39.733 \pm 0.871$ & $22.371 \pm 0.465$ & $6.427 \pm 0.364$ \\
 & Pretraining & RP-pretrained & $10.703 \pm 0.262$ & $13.322 \pm 0.267$ & $78.742 \pm 0.923$ & $65.665 \pm 0.960$ & $39.677 \pm 0.960$ \\
 & Pretraining & RPTS-pretrained & $9.875 \pm 0.072$ & $12.113 \pm 0.199$ & $75.598 \pm 1.503$ & $61.658 \pm 1.466$ & $35.198 \pm 1.112$ \\
\midrule
DimeNet++ & Benchmark & RP & $11.541 \pm 0.063$ & $14.244 \pm 0.138$ & $81.608 \pm 0.394$ & $70.006 \pm 0.632$ & $43.489 \pm 1.688$ \\
 & Benchmark & RPTS & $3.613 \pm 0.237$ & $4.340 \pm 0.323$ & $37.257 \pm 3.299$ & $20.924 \pm 2.339$ & $7.679 \pm 0.765$ \\
 & Pretraining & RP-pretrained & $11.545 \pm 0.209$ & $14.370 \pm 0.362$ & $82.332 \pm 0.475$ & $69.950 \pm 1.448$ & $44.018 \pm 1.187$ \\
 & Pretraining & RPTS-pretrained & $11.510 \pm 0.567$ & $14.217 \pm 0.630$ & $79.744 \pm 2.096$ & $67.724 \pm 2.796$ & $43.406 \pm 2.005$ \\
\midrule
GemNet-T & Benchmark & RP & $11.943 \pm 0.240$ & $14.895 \pm 0.409$ & $81.775 \pm 1.760$ & $69.866 \pm 1.753$ & $45.131 \pm 0.675$ \\
 & Benchmark & RPTS & $3.708 \pm 0.076$ & $4.558 \pm 0.122$ & $39.149 \pm 1.612$ & $22.983 \pm 0.960$ & $8.013 \pm 0.083$ \\
 & Pretraining & RP-pretrained & $11.758 \pm 0.265$ & $14.660 \pm 0.358$ & $81.080 \pm 1.133$ & $68.809 \pm 1.935$ & $44.380 \pm 1.628$ \\
 & Pretraining & RPTS-pretrained & $11.177 \pm 0.029$ & $14.042 \pm 0.060$ & $80.551 \pm 0.963$ & $68.753 \pm 0.824$ & $42.988 \pm 0.805$ \\
\midrule
ClofNet & Benchmark & RP & $8.591 \pm 0.070$ & $10.579 \pm 0.050$ & $72.426 \pm 0.900$ & $56.149 \pm 1.089$ & $29.410 \pm 0.568$ \\
 & Benchmark & RPTS & $3.477 \pm 0.039$ & $4.201 \pm 0.061$ & $40.262 \pm 0.877$ & $21.425 \pm 0.386$ & $5.871 \pm 0.592$ \\
 & Pretraining & RP-pretrained & $8.614 \pm 0.075$ & $10.565 \pm 0.048$ & $71.341 \pm 1.112$ & $55.760 \pm 0.796$ & $29.577 \pm 0.537$ \\
 & Pretraining & RPTS-pretrained & $8.050 \pm 0.329$ & $9.870 \pm 0.287$ & $68.809 \pm 0.757$ & $52.365 \pm 2.271$ & $26.739 \pm 2.153$ \\
\midrule
MACE & Benchmark & RP & $9.181 \pm 0.073$ & $11.409 \pm 0.107$ & $72.899 \pm 0.337$ & $58.097 \pm 1.312$ & $32.526 \pm 0.811$ \\
 & Benchmark & RPTS & $3.172 \pm 0.029$ & $3.867 \pm 0.065$ & $36.505 \pm 1.598$ & $18.114 \pm 1.066$ & $4.814 \pm 0.556$ \\
 & Pretraining & RP-pretrained & $9.073 \pm 0.245$ & $11.330 \pm 0.395$ & $72.593 \pm 0.460$ & $57.067 \pm 1.451$ & $32.304 \pm 1.183$ \\
 & Pretraining & RPTS-pretrained & $8.443 \pm 0.306$ & $10.482 \pm 0.426$ & $69.254 \pm 0.757$ & $54.480 \pm 2.038$ & $29.048 \pm 2.624$ \\
\end{longtable}
\endgroup

\begingroup\scriptsize
\setlength{\tabcolsep}{3.0pt}
\renewcommand{\arraystretch}{1.05}
\begin{longtable}{@{}llcccc@{}}
\caption{Grambow Unified direct TS information and paired TS-aware pretraining gains. For each lower-is-better metric, $\Delta_{\rm TS}=M(\mathrm{RP})-M(\mathrm{RPTS})$ and $\Delta_{\rm transfer}=M(\mathrm{RP\mbox{-}pretrained})-M(\mathrm{RPTS\mbox{-}pretrained})$. Intervals are 95\% paired-record and hierarchical seed--record bootstrap intervals for $\Delta_{\rm transfer}$ (20,000 draws). SchNet denotes SchNet-1M.}\label{tab:tsirl-grambow-transfer}\\
\toprule
Encoder & Metric & $\Delta_{\rm TS}$ & $\Delta_{\rm transfer}$ & Paired 95\% CI & Hier. 95\% CI \\
\midrule\endfirsthead
\toprule
Encoder & Metric & $\Delta_{\rm TS}$ & $\Delta_{\rm transfer}$ & Paired 95\% CI & Hier. 95\% CI \\
\midrule\endhead
\midrule\multicolumn{6}{r}{Continued on next page}\\\endfoot
\bottomrule\endlastfoot
SchNet & MAE & $7.411 \pm 0.320$ & $0.894 \pm 0.333$ & $[0.585, 1.202]$ & $[0.497, 1.300]$ \\
 & MAPE & $9.469 \pm 0.351$ & $1.195 \pm 0.499$ & $[0.810, 1.581]$ & $[0.683, 1.799]$ \\
 & $q_3$ & $38.091 \pm 4.086$ & $2.977 \pm 2.796$ & $[1.308, 4.674]$ & $[-0.250, 5.815]$ \\
 & $q_5$ & $42.933 \pm 4.592$ & $5.398 \pm 2.975$ & $[3.422, 7.373]$ & $[2.003, 8.542]$ \\
 & $q_{10}$ & $35.448 \pm 3.094$ & $5.175 \pm 2.208$ & $[3.339, 7.012]$ & $[2.755, 7.902]$ \\
\midrule
PaiNN & MAE & $7.238 \pm 0.234$ & $0.828 \pm 0.326$ & $[0.623, 1.037]$ & $[0.511, 1.207]$ \\
 & MAPE & $9.082 \pm 0.386$ & $1.209 \pm 0.466$ & $[0.923, 1.503]$ & $[0.746, 1.733]$ \\
 & $q_3$ & $38.731 \pm 2.223$ & $3.144 \pm 2.161$ & $[1.475, 4.869]$ & $[0.723, 5.899]$ \\
 & $q_5$ & $43.378 \pm 1.139$ & $4.007 \pm 1.343$ & $[2.198, 5.815]$ & $[1.864, 6.093]$ \\
 & $q_{10}$ & $33.751 \pm 1.499$ & $4.480 \pm 0.869$ & $[2.977, 5.982]$ & $[2.866, 6.093]$ \\
\midrule
DimeNet++ & MAE & $7.928 \pm 0.294$ & $0.035 \pm 0.497$ & $[-0.260, 0.327]$ & $[-0.536, 0.529]$ \\
 & MAPE & $9.903 \pm 0.441$ & $0.153 \pm 0.378$ & $[-0.244, 0.544]$ & $[-0.365, 0.650]$ \\
 & $q_3$ & $44.352 \pm 3.225$ & $2.588 \pm 1.920$ & $[0.835, 4.313]$ & $[0.139, 5.064]$ \\
 & $q_5$ & $49.082 \pm 2.968$ & $2.226 \pm 2.952$ & $[0.306, 4.146]$ & $[-0.835, 5.732]$ \\
 & $q_{10}$ & $35.810 \pm 2.087$ & $0.612 \pm 2.132$ & $[-1.252, 2.504]$ & $[-1.920, 3.339]$ \\
\midrule
GemNet-T & MAE & $8.235 \pm 0.316$ & $0.581 \pm 0.287$ & $[0.245, 0.921]$ & $[0.205, 0.964]$ \\
 & MAPE & $10.338 \pm 0.526$ & $0.618 \pm 0.362$ & $[0.159, 1.075]$ & $[0.138, 1.120]$ \\
 & $q_3$ & $42.627 \pm 2.966$ & $0.529 \pm 1.670$ & $[-1.280, 2.337]$ & $[-1.753, 2.782]$ \\
 & $q_5$ & $46.884 \pm 2.367$ & $0.056 \pm 2.267$ & $[-2.059, 2.142]$ & $[-2.643, 3.033]$ \\
 & $q_{10}$ & $37.117 \pm 0.748$ & $1.391 \pm 2.279$ & $[-0.668, 3.506]$ & $[-1.280, 4.313]$ \\
\midrule
ClofNet & MAE & $5.115 \pm 0.106$ & $0.564 \pm 0.361$ & $[0.342, 0.788]$ & $[0.196, 0.961]$ \\
 & MAPE & $6.378 \pm 0.095$ & $0.694 \pm 0.304$ & $[0.408, 0.982]$ & $[0.323, 1.079]$ \\
 & $q_3$ & $32.165 \pm 1.672$ & $2.532 \pm 1.856$ & $[0.612, 4.452]$ & $[0.111, 5.092]$ \\
 & $q_5$ & $34.725 \pm 1.448$ & $3.395 \pm 2.280$ & $[1.419, 5.370]$ & $[0.668, 6.288]$ \\
 & $q_{10}$ & $23.539 \pm 0.083$ & $2.838 \pm 1.881$ & $[1.224, 4.480]$ & $[0.473, 4.953]$ \\
\midrule
MACE & MAE & $6.009 \pm 0.052$ & $0.629 \pm 0.226$ & $[0.370, 0.893]$ & $[0.319, 0.955]$ \\
 & MAPE & $7.542 \pm 0.051$ & $0.847 \pm 0.427$ & $[0.504, 1.195]$ & $[0.369, 1.370]$ \\
 & $q_3$ & $36.394 \pm 1.593$ & $3.339 \pm 0.521$ & $[1.419, 5.232]$ & $[1.363, 5.315]$ \\
 & $q_5$ & $39.983 \pm 0.742$ & $2.588 \pm 1.881$ & $[0.556, 4.591]$ & $[0.028, 5.259]$ \\
 & $q_{10}$ & $27.713 \pm 0.383$ & $3.255 \pm 1.559$ & $[1.503, 4.981]$ & $[1.029, 5.398]$ \\
\end{longtable}
\endgroup

\begingroup\scriptsize
\setlength{\tabcolsep}{1.6pt}
\renewcommand{\arraystretch}{1.05}
\begin{longtable}{@{}lllccccc@{}}
\caption{DORTS benchmark and paired pretraining results over three seeds. MAE is in kcal/mol; all other metrics are percentages; lower is better. RPTS is a non-deployable oracle, whereas RP-pretrained and RPTS-pretrained use only reactants and products at inference. SchNet denotes SchNet-1M.}\label{tab:tsirl-dorts-absolute}\\
\toprule
Encoder & Role & Method & MAE $\downarrow$ & MAPE $\downarrow$ & $q_3\downarrow$ & $q_5\downarrow$ & $q_{10}\downarrow$ \\
\midrule\endfirsthead
\toprule
Encoder & Role & Method & MAE $\downarrow$ & MAPE $\downarrow$ & $q_3\downarrow$ & $q_5\downarrow$ & $q_{10}\downarrow$ \\
\midrule\endhead
\midrule\multicolumn{8}{r}{Continued on next page}\\\endfoot
\bottomrule\endlastfoot
SchNet & Benchmark & RP & $5.208 \pm 0.029$ & $32.347 \pm 5.374$ & $52.116 \pm 0.736$ & $33.817 \pm 0.985$ & $12.414 \pm 0.458$ \\
 & Benchmark & RPTS & $3.865 \pm 0.098$ & $24.088 \pm 4.264$ & $41.677 \pm 1.478$ & $22.975 \pm 1.280$ & $6.771 \pm 0.527$ \\
 & Pretraining & RP-pretrained & $5.053 \pm 0.059$ & $27.519 \pm 3.065$ & $50.423 \pm 0.605$ & $32.205 \pm 1.143$ & $12.092 \pm 0.484$ \\
 & Pretraining & RPTS-pretrained & $4.662 \pm 0.044$ & $25.236 \pm 0.940$ & $46.836 \pm 1.401$ & $29.061 \pm 1.097$ & $10.842 \pm 1.056$ \\
\midrule
PaiNN & Benchmark & RP & $5.648 \pm 0.214$ & $29.806 \pm 4.430$ & $55.905 \pm 1.187$ & $39.097 \pm 2.491$ & $14.672 \pm 1.124$ \\
 & Benchmark & RPTS & $3.889 \pm 0.147$ & $21.994 \pm 2.193$ & $42.120 \pm 1.174$ & $22.249 \pm 0.913$ & $6.892 \pm 0.967$ \\
 & Pretraining & RP-pretrained & $5.612 \pm 0.185$ & $30.661 \pm 4.038$ & $55.623 \pm 1.033$ & $39.097 \pm 2.721$ & $14.470 \pm 1.241$ \\
 & Pretraining & RPTS-pretrained & $5.308 \pm 0.036$ & $29.073 \pm 5.651$ & $54.897 \pm 0.554$ & $35.349 \pm 0.891$ & $12.777 \pm 0.252$ \\
\midrule
DimeNet++ & Benchmark & RP & $5.299 \pm 0.079$ & $27.645 \pm 1.370$ & $52.640 \pm 2.014$ & $34.301 \pm 1.014$ & $13.865 \pm 1.223$ \\
 & Benchmark & RPTS & $3.425 \pm 0.088$ & $16.560 \pm 3.351$ & $35.268 \pm 0.729$ & $18.501 \pm 0.436$ & $5.401 \pm 0.349$ \\
 & Pretraining & RP-pretrained & $5.292 \pm 0.075$ & $28.461 \pm 2.939$ & $52.640 \pm 2.014$ & $33.656 \pm 1.847$ & $13.503 \pm 0.559$ \\
 & Pretraining & RPTS-pretrained & $5.222 \pm 0.037$ & $26.767 \pm 1.134$ & $52.600 \pm 0.673$ & $33.938 \pm 1.223$ & $12.495 \pm 0.425$ \\
\midrule
GemNet-T & Benchmark & RP & $5.093 \pm 0.174$ & $23.863 \pm 3.267$ & $51.270 \pm 0.640$ & $32.285 \pm 0.913$ & $12.374 \pm 0.916$ \\
 & Benchmark & RPTS & $3.565 \pm 0.081$ & $17.692 \pm 1.496$ & $37.283 \pm 1.878$ & $19.629 \pm 0.858$ & $6.489 \pm 0.304$ \\
 & Pretraining & RP-pretrained & $5.070 \pm 0.217$ & $23.796 \pm 1.639$ & $49.053 \pm 0.777$ & $32.124 \pm 0.666$ & $12.656 \pm 1.282$ \\
 & Pretraining & RPTS-pretrained & $4.869 \pm 0.288$ & $25.592 \pm 1.399$ & $50.020 \pm 2.467$ & $31.318 \pm 2.833$ & $11.649 \pm 1.651$ \\
\midrule
ClofNet & Benchmark & RP & $4.776 \pm 0.036$ & $27.870 \pm 5.104$ & $50.141 \pm 1.097$ & $31.237 \pm 0.489$ & $10.077 \pm 0.425$ \\
 & Benchmark & RPTS & $3.424 \pm 0.101$ & $19.258 \pm 4.210$ & $39.057 \pm 2.056$ & $19.629 \pm 1.573$ & $4.837 \pm 0.846$ \\
 & Pretraining & RP-pretrained & $4.737 \pm 0.030$ & $29.474 \pm 5.644$ & $50.584 \pm 1.282$ & $30.713 \pm 0.320$ & $9.754 \pm 0.559$ \\
 & Pretraining & RPTS-pretrained & $4.427 \pm 0.053$ & $24.620 \pm 3.974$ & $46.957 \pm 1.573$ & $27.973 \pm 0.503$ & $9.311 \pm 0.726$ \\
\midrule
MACE & Benchmark & RP & $4.965 \pm 0.107$ & $26.409 \pm 2.743$ & $51.915 \pm 1.762$ & $33.253 \pm 1.998$ & $11.165 \pm 0.787$ \\
 & Benchmark & RPTS & $3.245 \pm 0.026$ & $23.114 \pm 3.015$ & $35.429 \pm 0.363$ & $17.009 \pm 1.211$ & $4.877 \pm 0.389$ \\
 & Pretraining & RP-pretrained & $4.941 \pm 0.081$ & $28.269 \pm 3.513$ & $53.366 \pm 0.823$ & $32.487 \pm 1.458$ & $11.245 \pm 0.990$ \\
 & Pretraining & RPTS-pretrained & $4.583 \pm 0.067$ & $24.906 \pm 5.741$ & $50.141 \pm 0.140$ & $31.520 \pm 0.458$ & $10.157 \pm 0.527$ \\
\end{longtable}
\endgroup

\begingroup\scriptsize
\setlength{\tabcolsep}{3.0pt}
\renewcommand{\arraystretch}{1.05}
\begin{longtable}{@{}llcccc@{}}
\caption{DORTS direct TS information and paired TS-aware pretraining gains. For each lower-is-better metric, $\Delta_{\rm TS}=M(\mathrm{RP})-M(\mathrm{RPTS})$ and $\Delta_{\rm transfer}=M(\mathrm{RP\mbox{-}pretrained})-M(\mathrm{RPTS\mbox{-}pretrained})$. Intervals are 95\% paired-record and hierarchical seed--record bootstrap intervals for $\Delta_{\rm transfer}$ (20,000 draws). SchNet denotes SchNet-1M.}\label{tab:tsirl-dorts-transfer}\\
\toprule
Encoder & Metric & $\Delta_{\rm TS}$ & $\Delta_{\rm transfer}$ & Paired 95\% CI & Hier. 95\% CI \\
\midrule\endfirsthead
\toprule
Encoder & Metric & $\Delta_{\rm TS}$ & $\Delta_{\rm transfer}$ & Paired 95\% CI & Hier. 95\% CI \\
\midrule\endhead
\midrule\multicolumn{6}{r}{Continued on next page}\\\endfoot
\bottomrule\endlastfoot
SchNet & MAE & $1.343 \pm 0.071$ & $0.391 \pm 0.046$ & $[0.235, 0.550]$ & $[0.247, 0.533]$ \\
 & MAPE & $8.259 \pm 4.230$ & $2.284 \pm 2.602$ & $[0.090, 5.798]$ & $[-0.647, 6.733]$ \\
 & $q_3$ & $10.439 \pm 1.463$ & $3.587 \pm 2.003$ & $[1.532, 5.683]$ & $[0.927, 6.288]$ \\
 & $q_5$ & $10.842 \pm 0.458$ & $3.144 \pm 0.673$ & $[1.330, 4.917]$ & $[1.370, 4.877]$ \\
 & $q_{10}$ & $5.643 \pm 0.503$ & $1.249 \pm 1.531$ & $[0.040, 2.459]$ & $[-0.443, 3.063]$ \\
\midrule
PaiNN & MAE & $1.760 \pm 0.357$ & $0.304 \pm 0.156$ & $[0.124, 0.484]$ & $[0.112, 0.513]$ \\
 & MAPE & $7.812 \pm 4.196$ & $1.588 \pm 7.445$ & $[-0.315, 4.074]$ & $[-8.191, 10.224]$ \\
 & $q_3$ & $13.785 \pm 2.332$ & $0.726 \pm 0.484$ & $[-1.572, 2.983]$ & $[-1.290, 2.741]$ \\
 & $q_5$ & $16.848 \pm 3.389$ & $3.748 \pm 2.150$ & $[1.854, 5.643]$ & $[1.249, 6.489]$ \\
 & $q_{10}$ & $7.779 \pm 2.046$ & $1.693 \pm 1.033$ & $[0.403, 2.983]$ & $[0.161, 3.225]$ \\
\midrule
DimeNet++ & MAE & $1.874 \pm 0.066$ & $0.070 \pm 0.058$ & $[-0.149, 0.291]$ & $[-0.129, 0.270]$ \\
 & MAPE & $11.085 \pm 2.301$ & $1.694 \pm 3.875$ & $[0.127, 3.666]$ & $[-2.116, 6.906]$ \\
 & $q_3$ & $17.372 \pm 1.304$ & $0.040 \pm 1.432$ & $[-2.338, 2.418]$ & $[-2.580, 2.701]$ \\
 & $q_5$ & $15.800 \pm 1.443$ & $-0.282 \pm 1.282$ & $[-2.378, 1.814]$ & $[-2.499, 2.015]$ \\
 & $q_{10}$ & $8.464 \pm 1.108$ & $1.008 \pm 0.252$ & $[-0.484, 2.499]$ & $[-0.403, 2.378]$ \\
\midrule
GemNet-T & MAE & $1.528 \pm 0.140$ & $0.201 \pm 0.074$ & $[0.030, 0.372]$ & $[0.030, 0.369]$ \\
 & MAPE & $6.171 \pm 1.922$ & $-1.796 \pm 3.002$ & $[-6.561, 1.064]$ & $[-7.389, 2.154]$ \\
 & $q_3$ & $13.986 \pm 1.940$ & $-0.967 \pm 1.814$ & $[-3.105, 1.129]$ & $[-3.668, 1.612]$ \\
 & $q_5$ & $12.656 \pm 0.070$ & $0.806 \pm 2.168$ & $[-1.048, 2.620]$ & $[-2.015, 3.305]$ \\
 & $q_{10}$ & $5.885 \pm 0.666$ & $1.008 \pm 0.369$ & $[-0.161, 2.177]$ & $[-0.202, 2.217]$ \\
\midrule
ClofNet & MAE & $1.352 \pm 0.134$ & $0.310 \pm 0.073$ & $[0.141, 0.478]$ & $[0.142, 0.481]$ \\
 & MAPE & $8.612 \pm 9.298$ & $4.854 \pm 4.524$ & $[-2.313, 16.819]$ & $[-1.155, 14.889]$ \\
 & $q_3$ & $11.084 \pm 3.107$ & $3.628 \pm 1.227$ & $[1.330, 5.925]$ & $[1.088, 6.167]$ \\
 & $q_5$ & $11.608 \pm 1.486$ & $2.741 \pm 0.252$ & $[0.846, 4.636]$ & $[0.886, 4.635]$ \\
 & $q_{10}$ & $5.240 \pm 0.970$ & $0.443 \pm 0.916$ & $[-0.605, 1.532]$ & $[-0.927, 1.733]$ \\
\midrule
MACE & MAE & $1.721 \pm 0.133$ & $0.358 \pm 0.057$ & $[0.124, 0.606]$ & $[0.152, 0.567]$ \\
 & MAPE & $3.294 \pm 0.359$ & $3.363 \pm 3.930$ & $[-0.130, 9.441]$ & $[-1.970, 11.912]$ \\
 & $q_3$ & $16.485 \pm 1.417$ & $3.225 \pm 0.875$ & $[0.645, 5.844]$ & $[0.685, 5.764]$ \\
 & $q_5$ & $16.243 \pm 3.156$ & $0.967 \pm 1.166$ & $[-1.331, 3.345]$ & $[-1.411, 3.305]$ \\
 & $q_{10}$ & $6.288 \pm 0.838$ & $1.088 \pm 1.486$ & $[-0.403, 2.580]$ & $[-0.846, 2.902]$ \\
\end{longtable}
\endgroup

\begingroup\scriptsize
\setlength{\tabcolsep}{1.6pt}
\renewcommand{\arraystretch}{1.05}
\begin{longtable}{@{}lllccccc@{}}
\caption{RGD1 v9 Core benchmark and paired pretraining results over three seeds. MAE is in kcal/mol; all other metrics are percentages; lower is better. RPTS is a non-deployable oracle, whereas RP-pretrained and RPTS-pretrained use only reactants and products at inference. SchNet denotes SchNet-1M.}\label{tab:tsirl-rgd1-absolute}\\
\toprule
Encoder & Role & Method & MAE $\downarrow$ & MAPE $\downarrow$ & $q_3\downarrow$ & $q_5\downarrow$ & $q_{10}\downarrow$ \\
\midrule\endfirsthead
\toprule
Encoder & Role & Method & MAE $\downarrow$ & MAPE $\downarrow$ & $q_3\downarrow$ & $q_5\downarrow$ & $q_{10}\downarrow$ \\
\midrule\endhead
\midrule\multicolumn{8}{r}{Continued on next page}\\\endfoot
\bottomrule\endlastfoot
SchNet & Benchmark & RP & $11.084 \pm 0.301$ & $27.249 \pm 0.860$ & $80.009 \pm 0.565$ & $67.370 \pm 1.075$ & $42.305 \pm 1.386$ \\
 & Benchmark & RPTS & $4.575 \pm 0.083$ & $12.009 \pm 0.342$ & $50.769 \pm 1.090$ & $30.665 \pm 0.891$ & $9.960 \pm 0.414$ \\
 & Pretraining & RP-pretrained & $11.083 \pm 0.293$ & $27.544 \pm 1.318$ & $79.810 \pm 0.732$ & $67.448 \pm 0.967$ & $42.280 \pm 1.441$ \\
 & Pretraining & RPTS-pretrained & $10.501 \pm 0.273$ & $26.421 \pm 1.051$ & $78.790 \pm 1.057$ & $65.725 \pm 1.337$ & $40.166 \pm 1.699$ \\
\midrule
PaiNN & Benchmark & RP & $11.777 \pm 0.072$ & $28.741 \pm 0.653$ & $81.200 \pm 0.657$ & $70.028 \pm 0.105$ & $45.333 \pm 0.411$ \\
 & Benchmark & RPTS & $4.460 \pm 0.046$ & $11.900 \pm 0.255$ & $48.623 \pm 0.770$ & $29.396 \pm 0.874$ & $9.700 \pm 0.105$ \\
 & Pretraining & RP-pretrained & $11.815 \pm 0.063$ & $28.860 \pm 0.933$ & $81.555 \pm 0.133$ & $69.691 \pm 0.187$ & $45.592 \pm 0.200$ \\
 & Pretraining & RPTS-pretrained & $11.395 \pm 0.185$ & $27.062 \pm 0.313$ & $80.567 \pm 0.382$ & $68.873 \pm 0.257$ & $43.951 \pm 0.694$ \\
\midrule
DimeNet++ & Benchmark & RP & $10.863 \pm 0.073$ & $26.694 \pm 0.163$ & $80.023 \pm 0.157$ & $67.630 \pm 0.689$ & $42.060 \pm 0.609$ \\
 & Benchmark & RPTS & $4.349 \pm 0.228$ & $11.521 \pm 0.652$ & $48.236 \pm 1.804$ & $28.302 \pm 2.076$ & $9.047 \pm 1.092$ \\
 & Pretraining & RP-pretrained & $10.840 \pm 0.037$ & $27.107 \pm 0.647$ & $79.842 \pm 0.234$ & $67.111 \pm 0.064$ & $41.719 \pm 0.091$ \\
 & Pretraining & RPTS-pretrained & $10.303 \pm 0.430$ & $24.622 \pm 1.521$ & $78.972 \pm 1.289$ & $66.112 \pm 1.782$ & $39.616 \pm 1.963$ \\
\midrule
GemNet-T & Benchmark & RP & $11.301 \pm 0.080$ & $27.721 \pm 0.093$ & $80.389 \pm 0.280$ & $68.081 \pm 0.391$ & $43.204 \pm 0.722$ \\
 & Benchmark & RPTS & $4.185 \pm 0.054$ & $11.393 \pm 0.159$ & $45.454 \pm 0.423$ & $26.156 \pm 0.606$ & $8.659 \pm 0.171$ \\
 & Pretraining & RP-pretrained & $11.285 \pm 0.082$ & $27.581 \pm 0.729$ & $80.322 \pm 0.316$ & $67.996 \pm 0.309$ & $43.069 \pm 0.302$ \\
 & Pretraining & RPTS-pretrained & $10.822 \pm 0.209$ & $26.018 \pm 0.672$ & $79.192 \pm 0.705$ & $66.542 \pm 0.233$ & $41.243 \pm 0.791$ \\
\midrule
ClofNet & Benchmark & RP & $9.657 \pm 0.035$ & $22.994 \pm 0.357$ & $77.842 \pm 0.204$ & $64.290 \pm 0.297$ & $37.182 \pm 0.330$ \\
 & Benchmark & RPTS & $4.115 \pm 0.017$ & $10.247 \pm 0.315$ & $48.204 \pm 0.305$ & $27.335 \pm 0.264$ & $7.483 \pm 0.119$ \\
 & Pretraining & RP-pretrained & $9.634 \pm 0.099$ & $22.540 \pm 0.480$ & $78.073 \pm 0.380$ & $63.810 \pm 0.471$ & $36.968 \pm 0.409$ \\
 & Pretraining & RPTS-pretrained & $9.509 \pm 0.081$ & $22.097 \pm 0.967$ & $77.522 \pm 0.246$ & $63.749 \pm 0.089$ & $35.991 \pm 0.612$ \\
\midrule
MACE & Benchmark & RP & $10.243 \pm 0.090$ & $24.668 \pm 0.293$ & $79.327 \pm 0.133$ & $66.244 \pm 0.429$ & $39.701 \pm 0.512$ \\
 & Benchmark & RPTS & $4.141 \pm 0.023$ & $9.970 \pm 0.227$ & $47.674 \pm 0.541$ & $27.211 \pm 0.198$ & $7.473 \pm 0.150$ \\
 & Pretraining & RP-pretrained & $10.353 \pm 0.092$ & $24.413 \pm 0.859$ & $79.508 \pm 0.402$ & $66.581 \pm 0.144$ & $40.369 \pm 0.531$ \\
 & Pretraining & RPTS-pretrained & $10.047 \pm 0.121$ & $24.360 \pm 0.331$ & $78.894 \pm 0.571$ & $65.800 \pm 0.532$ & $39.079 \pm 0.549$ \\
\end{longtable}
\endgroup

\begingroup\scriptsize
\setlength{\tabcolsep}{3.0pt}
\renewcommand{\arraystretch}{1.05}
\begin{longtable}{@{}llcccc@{}}
\caption{RGD1 v9 Core direct TS information and paired TS-aware pretraining gains. For each lower-is-better metric, $\Delta_{\rm TS}=M(\mathrm{RP})-M(\mathrm{RPTS})$ and $\Delta_{\rm transfer}=M(\mathrm{RP\mbox{-}pretrained})-M(\mathrm{RPTS\mbox{-}pretrained})$. Intervals are 95\% paired-record and hierarchical seed--record bootstrap intervals for $\Delta_{\rm transfer}$ (20,000 draws). SchNet denotes SchNet-1M.}\label{tab:tsirl-rgd1-transfer}\\
\toprule
Encoder & Metric & $\Delta_{\rm TS}$ & $\Delta_{\rm transfer}$ & Paired 95\% CI & Hier. 95\% CI \\
\midrule\endfirsthead
\toprule
Encoder & Metric & $\Delta_{\rm TS}$ & $\Delta_{\rm transfer}$ & Paired 95\% CI & Hier. 95\% CI \\
\midrule\endhead
\midrule\multicolumn{6}{r}{Continued on next page}\\\endfoot
\bottomrule\endlastfoot
SchNet & MAE & $6.509 \pm 0.306$ & $0.582 \pm 0.422$ & $[0.472, 0.692]$ & $[0.167, 0.980]$ \\
 & MAPE & $15.240 \pm 0.669$ & $1.123 \pm 1.254$ & $[0.263, 2.093]$ & $[-0.330, 2.296]$ \\
 & $q_3$ & $29.240 \pm 1.279$ & $1.020 \pm 1.674$ & $[0.377, 1.649]$ & $[-0.650, 2.672]$ \\
 & $q_5$ & $36.705 \pm 1.040$ & $1.723 \pm 1.903$ & $[1.006, 2.420]$ & $[-0.185, 3.550]$ \\
 & $q_{10}$ & $32.346 \pm 1.286$ & $2.114 \pm 2.654$ & $[1.450, 2.779]$ & $[-0.462, 4.662]$ \\
\midrule
PaiNN & MAE & $7.317 \pm 0.105$ & $0.420 \pm 0.206$ & $[0.320, 0.521]$ & $[0.215, 0.630]$ \\
 & MAPE & $16.842 \pm 0.856$ & $1.799 \pm 1.233$ & $[1.064, 2.560]$ & $[0.570, 3.133]$ \\
 & $q_3$ & $32.576 \pm 1.179$ & $0.988 \pm 0.512$ & $[0.384, 1.581]$ & $[0.252, 1.727]$ \\
 & $q_5$ & $40.632 \pm 0.903$ & $0.817 \pm 0.077$ & $[0.160, 1.471]$ & $[0.181, 1.457]$ \\
 & $q_{10}$ & $35.632 \pm 0.417$ & $1.642 \pm 0.826$ & $[1.002, 2.281]$ & $[0.679, 2.605]$ \\
\midrule
DimeNet++ & MAE & $6.514 \pm 0.284$ & $0.537 \pm 0.433$ & $[0.434, 0.640]$ & $[0.202, 1.014]$ \\
 & MAPE & $15.173 \pm 0.775$ & $2.485 \pm 2.161$ & $[1.657, 3.590]$ & $[0.510, 4.836]$ \\
 & $q_3$ & $31.788 \pm 1.927$ & $0.871 \pm 1.143$ & $[0.242, 1.496]$ & $[-0.227, 2.164]$ \\
 & $q_5$ & $39.328 \pm 2.748$ & $0.998 \pm 1.768$ & $[0.302, 1.698]$ & $[-0.519, 2.949]$ \\
 & $q_{10}$ & $33.014 \pm 1.648$ & $2.104 \pm 2.015$ & $[1.450, 2.750]$ & $[0.345, 4.236]$ \\
\midrule
GemNet-T & MAE & $7.116 \pm 0.128$ & $0.463 \pm 0.290$ & $[0.363, 0.564]$ & $[0.206, 0.760]$ \\
 & MAPE & $16.328 \pm 0.222$ & $1.563 \pm 0.717$ & $[0.949, 2.282]$ & $[0.670, 2.492]$ \\
 & $q_3$ & $34.936 \pm 0.702$ & $1.130 \pm 1.019$ & $[0.508, 1.741]$ & $[0.085, 2.263]$ \\
 & $q_5$ & $41.925 \pm 0.918$ & $1.453 \pm 0.519$ & $[0.778, 2.121]$ & $[0.664, 2.253]$ \\
 & $q_{10}$ & $34.545 \pm 0.634$ & $1.826 \pm 0.961$ & $[1.215, 2.445]$ & $[0.835, 2.946]$ \\
\midrule
ClofNet & MAE & $5.541 \pm 0.021$ & $0.125 \pm 0.132$ & $[0.024, 0.225]$ & $[-0.032, 0.278]$ \\
 & MAPE & $12.747 \pm 0.445$ & $0.443 \pm 1.024$ & $[-0.062, 0.946]$ & $[-0.651, 1.605]$ \\
 & $q_3$ & $29.638 \pm 0.496$ & $0.551 \pm 0.626$ & $[-0.096, 1.212]$ & $[-0.306, 1.439]$ \\
 & $q_5$ & $36.954 \pm 0.373$ & $0.060 \pm 0.514$ & $[-0.679, 0.792]$ & $[-0.821, 0.913]$ \\
 & $q_{10}$ & $29.698 \pm 0.214$ & $0.977 \pm 0.678$ & $[0.313, 1.649]$ & $[0.085, 1.905]$ \\
\midrule
MACE & MAE & $6.103 \pm 0.105$ & $0.306 \pm 0.191$ & $[0.199, 0.413]$ & $[0.093, 0.493]$ \\
 & MAPE & $14.698 \pm 0.425$ & $0.053 \pm 1.062$ & $[-1.009, 0.911]$ & $[-1.367, 1.122]$ \\
 & $q_3$ & $31.653 \pm 0.644$ & $0.615 \pm 0.173$ & $[-0.028, 1.244]$ & $[-0.046, 1.272]$ \\
 & $q_5$ & $39.033 \pm 0.417$ & $0.782 \pm 0.675$ & $[0.071, 1.503]$ & $[-0.178, 1.691]$ \\
 & $q_{10}$ & $32.228 \pm 0.573$ & $1.290 \pm 0.936$ & $[0.608, 1.986]$ & $[0.185, 2.349]$ \\
\end{longtable}
\endgroup

\begingroup\scriptsize
\setlength{\tabcolsep}{1.6pt}
\renewcommand{\arraystretch}{1.05}
\begin{longtable}{@{}lllccccc@{}}
\caption{Cyclo-23-TS benchmark and paired pretraining results over three seeds. MAE is in kcal/mol; all other metrics are percentages; lower is better. RPTS is a non-deployable oracle, whereas RP-pretrained and RPTS-pretrained use only reactants and products at inference. SchNet denotes SchNet-1M.}\label{tab:tsirl-cyclo23-absolute}\\
\toprule
Encoder & Role & Method & MAE $\downarrow$ & MAPE $\downarrow$ & $q_3\downarrow$ & $q_5\downarrow$ & $q_{10}\downarrow$ \\
\midrule\endfirsthead
\toprule
Encoder & Role & Method & MAE $\downarrow$ & MAPE $\downarrow$ & $q_3\downarrow$ & $q_5\downarrow$ & $q_{10}\downarrow$ \\
\midrule\endhead
\midrule\multicolumn{8}{r}{Continued on next page}\\\endfoot
\bottomrule\endlastfoot
SchNet & Benchmark & RP & $2.827 \pm 0.091$ & $19.288 \pm 0.394$ & $34.010 \pm 1.503$ & $15.068 \pm 0.648$ & $3.137 \pm 0.320$ \\
 & Benchmark & RPTS & $2.281 \pm 0.030$ & $15.274 \pm 0.379$ & $25.215 \pm 1.820$ & $9.779 \pm 0.845$ & $1.968 \pm 0.426$ \\
 & Pretraining & RP-pretrained & $2.813 \pm 0.062$ & $19.175 \pm 0.110$ & $33.395 \pm 0.923$ & $15.191 \pm 0.768$ & $3.014 \pm 0.107$ \\
 & Pretraining & RPTS-pretrained & $2.693 \pm 0.038$ & $18.466 \pm 0.358$ & $31.980 \pm 0.746$ & $13.715 \pm 0.746$ & $2.645 \pm 0.282$ \\
\midrule
PaiNN & Benchmark & RP & $2.706 \pm 0.038$ & $19.275 \pm 0.371$ & $31.119 \pm 0.929$ & $14.084 \pm 0.947$ & $2.522 \pm 0.213$ \\
 & Benchmark & RPTS & $2.116 \pm 0.009$ & $13.949 \pm 0.232$ & $21.771 \pm 1.122$ & $7.995 \pm 0.384$ & $1.722 \pm 0.107$ \\
 & Pretraining & RP-pretrained & $2.674 \pm 0.016$ & $19.293 \pm 0.168$ & $32.042 \pm 0.768$ & $14.514 \pm 1.016$ & $2.583 \pm 0.185$ \\
 & Pretraining & RPTS-pretrained & $2.561 \pm 0.047$ & $18.394 \pm 0.383$ & $29.766 \pm 1.335$ & $12.854 \pm 1.409$ & $2.214 \pm 0.185$ \\
\midrule
DimeNet++ & Benchmark & RP & $3.289 \pm 0.106$ & $21.873 \pm 1.511$ & $42.005 \pm 1.547$ & $21.218 \pm 1.464$ & $3.752 \pm 1.081$ \\
 & Benchmark & RPTS & $1.808 \pm 0.671$ & $11.708 \pm 4.073$ & $17.466 \pm 11.399$ & $6.581 \pm 5.329$ & $1.415 \pm 0.852$ \\
 & Pretraining & RP-pretrained & $3.151 \pm 0.092$ & $20.940 \pm 0.900$ & $39.422 \pm 1.397$ & $19.988 \pm 0.910$ & $3.506 \pm 0.000$ \\
 & Pretraining & RPTS-pretrained & $2.553 \pm 0.579$ & $17.812 \pm 3.663$ & $30.750 \pm 11.422$ & $12.362 \pm 7.033$ & $2.276 \pm 0.593$ \\
\midrule
GemNet-T & Benchmark & RP & $2.539 \pm 0.058$ & $17.819 \pm 0.525$ & $30.566 \pm 1.612$ & $12.239 \pm 1.491$ & $2.276 \pm 0.213$ \\
 & Benchmark & RPTS & $1.768 \pm 0.061$ & $11.630 \pm 0.193$ & $16.851 \pm 1.714$ & $5.105 \pm 0.384$ & $0.800 \pm 0.213$ \\
 & Pretraining & RP-pretrained & $2.575 \pm 0.060$ & $18.038 \pm 0.451$ & $31.242 \pm 1.065$ & $12.485 \pm 0.593$ & $2.276 \pm 0.107$ \\
 & Pretraining & RPTS-pretrained & $2.425 \pm 0.035$ & $16.875 \pm 0.123$ & $28.782 \pm 0.804$ & $11.439 \pm 0.665$ & $2.091 \pm 0.107$ \\
\midrule
ClofNet & Benchmark & RP & $2.760 \pm 0.099$ & $18.371 \pm 0.452$ & $31.734 \pm 1.576$ & $14.699 \pm 1.491$ & $2.706 \pm 0.699$ \\
 & Benchmark & RPTS & $1.963 \pm 0.045$ & $12.141 \pm 0.267$ & $19.311 \pm 1.016$ & $8.118 \pm 1.027$ & $0.861 \pm 0.282$ \\
 & Pretraining & RP-pretrained & $2.693 \pm 0.056$ & $18.351 \pm 0.493$ & $31.181 \pm 0.665$ & $13.469 \pm 1.510$ & $2.460 \pm 0.464$ \\
 & Pretraining & RPTS-pretrained & $2.663 \pm 0.097$ & $17.549 \pm 0.507$ & $31.058 \pm 2.343$ & $13.100 \pm 1.027$ & $2.337 \pm 0.213$ \\
\midrule
MACE & Benchmark & RP & $2.395 \pm 0.045$ & $16.783 \pm 0.308$ & $26.261 \pm 1.503$ & $11.316 \pm 0.832$ & $2.460 \pm 0.213$ \\
 & Benchmark & RPTS & $1.338 \pm 0.017$ & $8.378 \pm 0.329$ & $8.364 \pm 0.648$ & $1.968 \pm 0.746$ & $0.185 \pm 0.000$ \\
 & Pretraining & RP-pretrained & $2.384 \pm 0.048$ & $16.617 \pm 0.406$ & $25.830 \pm 1.441$ & $11.501 \pm 1.016$ & $2.583 \pm 0.369$ \\
 & Pretraining & RPTS-pretrained & $2.312 \pm 0.029$ & $16.184 \pm 0.163$ & $25.215 \pm 0.699$ & $10.271 \pm 0.464$ & $1.968 \pm 0.107$ \\
\end{longtable}
\endgroup

\begingroup\scriptsize
\setlength{\tabcolsep}{3.0pt}
\renewcommand{\arraystretch}{1.05}
\begin{longtable}{@{}llcccc@{}}
\caption{Cyclo-23-TS direct TS information and paired TS-aware pretraining gains. For each lower-is-better metric, $\Delta_{\rm TS}=M(\mathrm{RP})-M(\mathrm{RPTS})$ and $\Delta_{\rm transfer}=M(\mathrm{RP\mbox{-}pretrained})-M(\mathrm{RPTS\mbox{-}pretrained})$. Intervals are 95\% paired-record and hierarchical seed--record bootstrap intervals for $\Delta_{\rm transfer}$ (20,000 draws). SchNet denotes SchNet-1M.}\label{tab:tsirl-cyclo23-transfer}\\
\toprule
Encoder & Metric & $\Delta_{\rm TS}$ & $\Delta_{\rm transfer}$ & Paired 95\% CI & Hier. 95\% CI \\
\midrule\endfirsthead
\toprule
Encoder & Metric & $\Delta_{\rm TS}$ & $\Delta_{\rm transfer}$ & Paired 95\% CI & Hier. 95\% CI \\
\midrule\endhead
\midrule\multicolumn{6}{r}{Continued on next page}\\\endfoot
\bottomrule\endlastfoot
SchNet & MAE & $0.546 \pm 0.093$ & $0.120 \pm 0.092$ & $[0.039, 0.199]$ & $[0.014, 0.239]$ \\
 & MAPE & $4.014 \pm 0.772$ & $0.709 \pm 0.370$ & $[0.100, 1.335]$ & $[-0.047, 1.469]$ \\
 & $q_3$ & $8.795 \pm 1.714$ & $1.415 \pm 1.503$ & $[-0.738, 3.506]$ & $[-0.984, 3.998]$ \\
 & $q_5$ & $5.289 \pm 0.213$ & $1.476 \pm 1.441$ & $[0.000, 2.952]$ & $[-0.431, 3.444]$ \\
 & $q_{10}$ & $1.169 \pm 0.648$ & $0.369 \pm 0.369$ & $[-0.123, 0.861]$ & $[-0.123, 0.984]$ \\
\midrule
PaiNN & MAE & $0.590 \pm 0.041$ & $0.113 \pm 0.051$ & $[0.050, 0.178]$ & $[0.021, 0.207]$ \\
 & MAPE & $5.327 \pm 0.411$ & $0.899 \pm 0.374$ & $[0.432, 1.389]$ & $[0.162, 1.729]$ \\
 & $q_3$ & $9.348 \pm 1.309$ & $2.276 \pm 1.973$ & $[0.492, 4.059]$ & $[-0.615, 5.289]$ \\
 & $q_5$ & $6.089 \pm 1.330$ & $1.661 \pm 2.312$ & $[0.554, 2.829]$ & $[-0.923, 4.244]$ \\
 & $q_{10}$ & $0.800 \pm 0.282$ & $0.369 \pm 0.320$ & $[-0.123, 0.923]$ & $[-0.123, 1.107]$ \\
\midrule
DimeNet++ & MAE & $1.481 \pm 0.762$ & $0.598 \pm 0.670$ & $[0.470, 0.729]$ & $[-0.117, 1.107]$ \\
 & MAPE & $10.165 \pm 5.467$ & $3.129 \pm 4.341$ & $[1.881, 4.267]$ & $[-1.417, 6.813]$ \\
 & $q_3$ & $24.539 \pm 12.945$ & $8.672 \pm 12.795$ & $[5.904, 11.439]$ & $[-4.797, 18.696]$ \\
 & $q_5$ & $14.637 \pm 6.416$ & $7.626 \pm 7.619$ & $[5.535, 9.717]$ & $[-0.369, 14.084]$ \\
 & $q_{10}$ & $2.337 \pm 1.591$ & $1.230 \pm 0.593$ & $[0.492, 2.030]$ & $[0.000, 2.399]$ \\
\midrule
GemNet-T & MAE & $0.771 \pm 0.114$ & $0.150 \pm 0.085$ & $[0.064, 0.238]$ & $[0.017, 0.280]$ \\
 & MAPE & $6.188 \pm 0.494$ & $1.163 \pm 0.524$ & $[0.458, 1.986]$ & $[0.205, 2.227]$ \\
 & $q_3$ & $13.715 \pm 3.261$ & $2.460 \pm 1.569$ & $[0.308, 4.613]$ & $[-0.738, 5.597]$ \\
 & $q_5$ & $7.134 \pm 1.503$ & $1.046 \pm 1.200$ & $[-0.492, 2.645]$ & $[-1.107, 3.260]$ \\
 & $q_{10}$ & $1.476 \pm 0.369$ & $0.185 \pm 0.000$ & $[-0.431, 0.861]$ & $[-0.554, 0.984]$ \\
\midrule
ClofNet & MAE & $0.797 \pm 0.055$ & $0.030 \pm 0.146$ & $[-0.085, 0.145]$ & $[-0.172, 0.222]$ \\
 & MAPE & $6.229 \pm 0.232$ & $0.802 \pm 0.884$ & $[-0.079, 1.741]$ & $[-0.581, 2.152]$ \\
 & $q_3$ & $12.423 \pm 0.852$ & $0.123 \pm 2.585$ & $[-2.583, 2.829]$ & $[-4.244, 4.121]$ \\
 & $q_5$ & $6.581 \pm 0.648$ & $0.369 \pm 2.496$ & $[-1.292, 2.091]$ & $[-2.952, 3.506]$ \\
 & $q_{10}$ & $1.845 \pm 0.976$ & $0.123 \pm 0.533$ & $[-0.677, 0.923]$ & $[-0.923, 1.230]$ \\
\midrule
MACE & MAE & $1.057 \pm 0.032$ & $0.073 \pm 0.077$ & $[0.002, 0.145]$ & $[-0.046, 0.189]$ \\
 & MAPE & $8.405 \pm 0.273$ & $0.433 \pm 0.245$ & $[-0.113, 0.975]$ & $[-0.387, 1.214]$ \\
 & $q_3$ & $17.897 \pm 0.976$ & $0.615 \pm 2.130$ & $[-1.415, 2.645]$ & $[-2.768, 3.813]$ \\
 & $q_5$ & $9.348 \pm 1.536$ & $1.230 \pm 0.593$ & $[-0.062, 2.583]$ & $[-0.492, 3.014]$ \\
 & $q_{10}$ & $2.276 \pm 0.213$ & $0.615 \pm 0.384$ & $[0.246, 1.046]$ & $[-0.062, 1.292]$ \\
\end{longtable}
\endgroup

\paragraph{Grambow unseen-family results.}
Table~\ref{tab:grambow-family-absolute} reports the six encoders in the
primary matrix on the separately trained depth-1
endpoint-edit-family split. These descriptive results use three seeds and
1,196 test reactions. The historical small-SchNet and LEFTNet variants are
outside the six-encoder scope of the present manuscript. The family key was
fixed before model results were available.

\begin{table}[htbp]
\centering
\scriptsize
\setlength{\tabcolsep}{4pt}
\caption{Grambow depth-1 unseen-family test MAE in kcal/mol, mean $\pm$
sample SD over three seeds. RPTS uses TS at inference; both pretrained
branches predict from R/P only.}
\label{tab:grambow-family-absolute}
\begin{tabular}{@{}lcccc@{}}
\toprule
Encoder & RP & RPTS & RP-pretrained & RPTS-pretrained \\
\midrule
SchNet-1M & $13.610\pm0.115$ & $6.390\pm0.069$ & $13.614\pm0.347$ & $13.158\pm0.203$ \\
PaiNN & $13.165\pm0.125$ & $5.248\pm0.041$ & $13.188\pm0.173$ & $12.497\pm0.078$ \\
DimeNet++ & $14.279\pm0.108$ & $5.180\pm0.084$ & $13.987\pm0.292$ & $13.230\pm0.058$ \\
GemNet-T & $14.110\pm0.257$ & $5.516\pm0.023$ & $14.046\pm0.195$ & $13.555\pm0.103$ \\
ClofNet & $11.142\pm0.051$ & $4.912\pm0.132$ & $11.054\pm0.135$ & $10.304\pm0.129$ \\
MACE & $11.886\pm0.273$ & $4.943\pm0.067$ & $11.877\pm0.233$ & $11.810\pm0.345$ \\
\bottomrule
\end{tabular}
\end{table}

\begin{figure}[htbp]
\centering
\includegraphics[width=\textwidth]{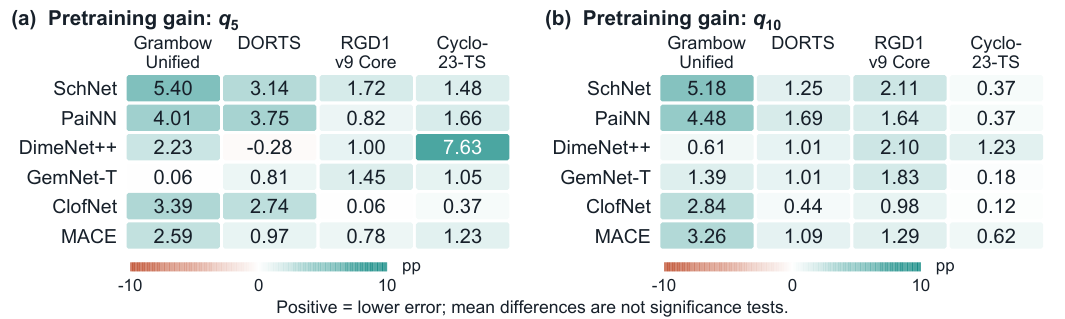}
\caption{Additional matched endpoint-only pretraining gains for
\textbf{(a)} $q_5$ and \textbf{(b)} $q_{10}$, complementing the cross-dataset MAE comparisons in this appendix. Values are three-seed mean
differences, $M(\mathrm{RP\mbox{-}pretrained})-
M(\mathrm{RPTS\mbox{-}pretrained})$, in percentage points. Positive values
indicate fewer predictions with absolute errors exceeding 5 or 10~kcal/mol,
respectively. The panels share a colour scale; colour does not indicate
statistical significance.}
\label{fig:tail-gains-appendix}
\end{figure}

\paragraph{Additional tail-error comparisons.}
Figure~\ref{fig:tail-gains-appendix} complements the MAE, MAPE, and $q_3$
comparisons tabulated above. Mean $q_5$ decreases
in 23 of 24 dataset--encoder pairs, and mean $q_{10}$ decreases in all 24.
The exception is DimeNet++ on DORTS, whose $q_5$ increases by 0.28
percentage points. These counts concern mean differences, not statistical
significance; the preceding tables report the corresponding confidence intervals.

\FloatBarrier

\subsection{Comparison with established barrier predictors}
\label{app:external-comparison}

Table~\ref{tab:grambow-baselines} extends the external comparison with
generated-TS prediction while holding the downstream encoder at ClofNet.
The generated-TS variants use additional pretrained generators.

\begin{table}[H]
\centering
\caption{Comparison with established barrier predictors on the 1,198
Grambow grouped-random test reactions. MAE is in kcal/mol. The deployment
strategies use ClofNet. $\dagger$ denotes one deterministic run; other
entries report mean $\pm$ sample SD over three predictor seeds. Bold marks
the lowest mean in this comparison.}
\label{tab:grambow-baselines}
\small
\setlength{\tabcolsep}{6pt}
\begin{tabular}{@{}lc@{}}
\toprule
Method & MAE \\
\midrule
Encoder transfer (A1; ClofNet) & $8.050\pm0.329$ \\
Generated TS (React-OT; ClofNet) & $7.679\pm0.236$ \\
Generated TS (TS-DFM; ClofNet) & $\mathbf{6.912\pm0.223}$ \\
\midrule
MFP + RF & $10.870\pm0.003$ \\
DRFP + RF & $13.600\pm0.030$ \\
RXNFP & $11.287\pm0.336$ \\
B$^2$R$^2_{\ell}$ + KRR & $18.557^{\dagger}$ \\
Graph2Ea / EGAT & $13.350\pm0.323$ \\
EquiReact (paper-spec) & $12.106\pm0.186$ \\
\bottomrule
\end{tabular}
\end{table}

\FloatBarrier

\section{Implementation and Reproducibility}
\label{app:implementation}

\subsection{Materials and reproduction entry points}
\label{app:materials}

The reproduction package separates archived-prediction evaluation from
checkpoint inference and training reconstruction. Its documentation in
\path{docs/REPRODUCIBILITY.md} describes the available scope and commands;
fixed IDs and partitions are indexed in \path{data/splits/}, filtering
records in \path{data/exclusions/}, and recovered training metadata in
\path{configs/training_runs.json}.

\subsection{Metric definitions}

The five metrics are defined in Section~\ref{sec:benchmark-metrics}.
MAE uses kcal/mol; MAPE and $q_3,q_5,q_{10}$ are percentages. All metrics
are lower-is-better, and $q_\tau$ uses a strict greater-than threshold.
Means and sample standard deviations are reported over seeds 0--2.
B$^2$R$^2_\ell$ with kernel ridge regression has one deterministic run.
Paired-record bootstrap resamples reaction IDs after seed averaging; the
hierarchical analysis resamples seeds and paired records within each sampled
seed. For the primary grouped-random comparisons, we report 95\% intervals
for paired MAE differences. The Grambow family-split table reports descriptive
three-seed means and sample standard deviations. For SchNet-1M and MACE, we
additionally report hierarchical seed-and-group intervals; the remaining four
encoders are not assigned inferential claims on this split.

\subsection{Optimization and checkpoint selection}
\label{app:optimization}

SchNet denotes the approximately one-million-parameter configuration.
Models minimize target-standardized mean squared error using training-only
normalization statistics. Checkpoints are selected by minimum validation MAE;
test metrics are never used for checkpoint selection. RP and RPTS views and
their pretrained descendants share data and seeds. Recorded epoch limits
and optimization exceptions are detailed below.
Optimizer state is not transferred into endpoint-only adaptation. Equal epoch
budgets do not imply equal floating-point cost because RPTS pretraining encodes
one additional molecular state.

\paragraph{Recorded optimization settings.}
Table~\ref{tab:recorded-training} reports settings recovered from the
selected runs. The available adaptation records specify AdamW, weight decay
$10^{-4}$, hidden dimension 128,
head dropout 0.2, a 2,000-epoch limit and early-stopping patience 200.
These are epoch limits, not a claim that every run trained for 2,000 epochs.
The table reports settings supported by archived run records rather than
substituting current defaults. Parameter counts include the encoder, state
normalization and RP head, exclude buffers, and may differ across datasets
with different element vocabularies. They must not be read as encoder-only
counts.

\begin{table}[htbp]\centering\small
\setlength{\tabcolsep}{4pt}
\caption{Recorded endpoint-adaptation settings. Batch sizes count reactions;
parameter counts are total trainable RP predictors, not encoder-only sizes.
Ranges retain run differences; SchNet always means SchNet-1M.}\label{tab:recorded-training}
\begin{tabular}{@{}llrrr@{}}
\toprule Dataset & Encoder & Batch & Learning rate & Parameters \\
\midrule
Grambow & SchNet & 256 & 0.001 & 1,133,185 \\
Grambow & PaiNN & 128 & 0.0001 & 1,371,265 \\
Grambow & DimeNet++ & 256 & 0.001 & 2,038,151 \\
Grambow & GemNet-T & 64 & 0.0001 & 2,013,778 \\
Grambow & ClofNet & 256 & 0.001 & 666,178 \\
Grambow & MACE & 128 & 0.001 & 1,066,113 \\
\midrule
DORTS & SchNet & 256 & 0.001 & 1,138,945 \\
DORTS & PaiNN & 128 & 0.0001 & 1,377,025 \\
DORTS & DimeNet++ & 256 & 0.001 & 2,043,911 \\
DORTS & GemNet-T & 64 & 0.0001 & 2,019,538 \\
DORTS & ClofNet & 256 & 0.001 & 671,938 \\
DORTS & MACE & 128 & 0.001 & 4,095,873 \\
\midrule
RGD1 Core & SchNet & 256 & 0.001 & 1,133,185 \\
RGD1 Core & PaiNN & 128 & 0.0001 & 1,371,265 \\
RGD1 Core & DimeNet++ & 256 & 0.001 & 2,038,151 \\
RGD1 Core & GemNet-T & 64 & 0.0001 & 2,013,778 \\
RGD1 Core & ClofNet & 256 & 0.001 & 666,178 \\
RGD1 Core & MACE & 128 & 0.001 & 1,066,113 \\
\midrule
Cyclo-23-TS & SchNet & 256 & 0.001 & 1,136,641 \\
Cyclo-23-TS & PaiNN & 32 & 0.0001 & 1,374,721 \\
Cyclo-23-TS & DimeNet++ & 16 & $5\times10^{-5}$--0.001 & 2,041,607 \\
Cyclo-23-TS & GemNet-T & 16 & 0.0001 & 2,017,234 \\
Cyclo-23-TS & ClofNet & 256 & 0.001 & 669,634 \\
Cyclo-23-TS & MACE & 8 & 0.001 & 2,883,969 \\
\bottomrule
\end{tabular}
\end{table}

\paragraph{Adaptation controls and training budgets.}
The RP-pretrained control (A0) continues from the complete validation-selected
RP parent. RPTS-pretrained (A1) replaces its encoder with the same-seed
RPTS encoder and retains the RP parent's prediction head and other
non-encoder parameters. Both branches adapt the full RP predictor; the
RPTS prediction head is not transferred into A1. Optimizer state is not
inherited. This comparison separates the encoder initialization from
ordinary RP-parent continuation, subject to the recorded optimization
exceptions.

\paragraph{Geometric neighborhoods.}
The retained encoder implementations specify distance cutoffs of
10~\AA{} (SchNet-1M), 12~\AA{} (PaiNN), 5~\AA{} (DimeNet++),
6~\AA{} (GemNet-T), 6.5~\AA{} (ClofNet), and 5~\AA{} (MACE).
These are implementation-level settings. Scheduler histories are not used as
comparison factors, so we report the recorded initial learning rates without
inferring unrecorded scheduler states.

\paragraph{Optimization exception.}
The accepted Cyclo-23-TS DimeNet++ bundle combines original and recovery
runs. Its RPTS parent uses learning rates $10^{-3}$ and $5\times10^{-5}$
across seeds. For endpoint adaptation, seed 2 uses $5\times10^{-5}$ for
RP-pretrained but $10^{-3}$ for RPTS-pretrained; seeds 0 and 1 use
$5\times10^{-5}$ for both branches. The reported aggregate is retained,
but is not a strictly learning-rate-matched attribution of TS exposure.
The lower-rate recovery settings address recorded optimization failures;
they are not evidence of a uniform learning-rate advantage for either
branch. This exception remains part of the reported result provenance,
and its aggregate cannot isolate TS exposure under identical optimization.
Equal epoch limits also do not imply equal pretraining compute.

\subsection{Pretraining-objective adaptations}
\label{app:objective-adaptations}

The Grambow objective comparison uses ClofNet and the same 1,198 frozen
test reactions. Pretext heads are discarded before endpoint adaptation;
only the encoder replaces that of the same-seed RP parent, whose remaining
parameters initialize the downstream model. Method sources are cited in
Section~\ref{sec:related-work}; the adaptations below do not claim
numerical parity with their original architectures. The two branches use
the complete RP or RPTS outer-training pool without compute matching.

\paragraph{CoordDenoise and GeoSSL-DDM.}
Coordinate denoising uses isotropic Gaussian coordinate noise with
$\sigma=0.04$~\AA{} and predicts the injected noise. GeoSSL-DDM instead uses
multiscale pair-distance scores, with coordinate noise of $0.3$~\AA{}, 50
distance-noise levels from $10$ to $0.01$~\AA{}, and weighting exponent $0.2$.
Both use 100 pretraining epochs under the frozen Grambow protocol.

\paragraph{EMPP-l1 and C-FREE-Norm.}
EMPP-l1 masks one atom per graph by physical deletion and predicts radial and
directional distributions from the retained neighbourhood. The ClofNet
adaptation is restricted to angular order $l_{\max}=1$ with 128 radial bins
and 20 pretraining epochs; it is not the original higher-order architecture.
C-FREE-Norm uses a contrast-free online/target-encoder objective with
normalized prediction and target vectors. Its geometric ego/node-complement
views and ClofNet backbone differ from the original multimodal model and its
paper-defined edge-complement views. We use 200 pretraining epochs and an EMA
coefficient scheduled from $0.995$ to $1.0$.

\paragraph{Energy-Referenced.}
Energy-Referenced supervises absolute electronic-plus-ZPE state energies after
a training-only elemental-reference subtraction. Element-reference
coefficients and residual normalization are fitted on outer-train R/P states,
then shared by both branches. The scalar energy head is discarded at transfer,
and inference requires no energy labels. This control differs from the
task-aligned strategy in its state-energy rather than barrier supervision,
not in whether the downstream head is inherited from the RP parent.

\subsection{Generated-TS inference settings}
\label{app:generated-ts-settings}

We use the pretrained React-OT and TS-DFM generators with the RPTS
predictor trained for each evaluation split and seed. React-OT uses
10 function evaluations with the midpoint solver; TS-DFM uses a step size
of 0.05 and the authors' L-BFGS coordinate reconstruction. For each split,
each generator produces one structure per reaction, shared across the six
encoders and three predictor seeds. Both generators cover all 1,198
grouped-random and 1,196 unseen-family test reactions. Predictor
normalization is retained, and all component weights remain frozen.

\end{document}